\documentclass[10pt,letterpaper,twocolumn]{article}
\usepackage[margin=0.8125in,top=1.375in,bottom=1.125in]{geometry}
\usepackage[T1]{fontenc}
\usepackage{times}
\usepackage{amsmath,amssymb,booktabs,multirow,pifont}
\usepackage{graphicx,xcolor}
\usepackage[format=plain,labelformat=simple,labelsep=period,font=small]{caption}
\usepackage[font=footnotesize,skip=3pt,subrefformat=parens]{subcaption}
\usepackage[numbers,sort&compress]{natbib}
\usepackage{hyperref}
\usepackage[capitalize]{cleveref}
\definecolor{linkblue}{rgb}{0.21,0.49,0.74}

\makeatletter
\renewcommand{\@maketitle}{%
    \begin{center}
        {\bfseries\fontsize{14}{17}\selectfont\@title\par}
        \vspace{22pt}
        {\large\begin{tabular}[t]{c}\@author\end{tabular}\par}
    \end{center}
    \vspace{14pt}%
}
\renewcommand{\@seccntformat}[1]{\csname the#1\endcsname.\ }
\renewcommand{\section}{%
    \@startsection{section}{1}{\z@}{-3.5ex plus -1ex minus -.2ex}%
        {1.5ex plus .2ex}{\normalfont\large\bfseries}}
\renewcommand{\subsection}{%
    \@startsection{subsection}{2}{\z@}{-2.5ex plus -1ex minus -.2ex}%
        {1ex plus .2ex}{\normalfont\normalsize\bfseries}}
\makeatother

\renewenvironment{abstract}{%
    \begin{center}\large\bfseries Abstract\end{center}
    \itshape\noindent\ignorespaces
}{\par\vspace{1em}}

\newcommand{\cmark}{\ding{51}}
\newcommand{\xmark}{\ding{55}}
\newcommand{\gr}[1]{\textcolor[gray]{0.43}{#1}}
\Crefname{figure}{Figure}{Figures}
\Crefname{equation}{Equation}{Equations}
\Crefname{appendix}{Section}{Sections}
\Crefname{subappendix}{Section}{Sections}

\title{DeCaF: Decoder-Calibrated Flow Matching Preserves\\Stimulus Information in Synthetic Visual EEG}
\author{%
    Moritz Nicolas Andres\textsuperscript{1,2} \quad Marisa Ripoll\textsuperscript{1,2}
    \quad Abbas Sohrabpour\textsuperscript{1} \quad Antonino Greco\textsuperscript{3}\\
    Siegfried Wahl\textsuperscript{3,4} \quad Markus Siegel\textsuperscript{3}
    \quad Christoph Dinh\textsuperscript{4} \quad Sheraz Khan\textsuperscript{1}\\[5pt]
    {\normalfont \textsuperscript{1}Athinoula A. Martinos Center for Biomedical Imaging, Massachusetts General Hospital,}\\
    {\normalfont Harvard Medical School, Charlestown, MA, USA}\\
    {\normalfont \textsuperscript{2}Technical University of Munich, Germany}\\
    {\normalfont \textsuperscript{3}University of T\"ubingen, Germany
    \quad \textsuperscript{4}Carl Zeiss AG}\\
    {\small\texttt{\href{mailto:moritz.andres@tum.de}{moritz.andres@tum.de}}}%
}
\date{}
\hypersetup{
    colorlinks,allcolors=linkblue,urlcolor=black,
    pdftitle={DeCaF: Decoder-Calibrated Flow Matching Preserves Stimulus Information in Synthetic Visual EEG},
    pdfauthor={Moritz Nicolas Andres, Marisa Ripoll, Abbas Sohrabpour, Antonino Greco, Siegfried Wahl, Markus Siegel, Christoph Dinh, Sheraz Khan}
}

\begin{document}
\maketitle
\thispagestyle{empty}
\begin{abstract}
Generative models of neural activity can now synthesize EEG responses to natural images that closely match recorded trials in their waveforms and spectra. Whether these synthetic responses also carry the information about the image that evoked them, however, has not been tested directly.
We address this question with EEG-to-image decoding, measuring how well images are retrieved from synthetic EEG and how well decoders trained on synthetic EEG transfer to real recordings. Under this evaluation, several existing generators lose most of the image-specific information despite matching the signal statistics of real EEG.
We introduce Decoder-Calibrated Flow (DeCaF), an image-conditioned flow-matching model that is calibrated during training by a frozen EEG decoder that rewards recoverable stimulus information.
On THINGS-EEG2, DeCaF achieves the highest retrieval among the tested generators, its synthetic trials train the decoders that transfer best to real EEG, and it has the lowest spectral distance to recorded single trials.
Adding DeCaF trials to the recordings raises top-5 retrieval on averaged real EEG from 71.8\% to 82.6\%, almost three times the gain of the strongest baseline, and gives the largest gain for single trials as well.
These results show that synthetic EEG can complement recorded data, letting neuroscience experiments and visual brain-computer interfaces learn from image collections beyond the recordings that can be collected.
Our code is open source and available on \href{https://github.com/moritzandres/decaf}{\textcolor{linkblue}{GitHub}}.
\end{abstract}

% =========================================================================
\section{Introduction}
\label{sec:intro}
% =========================================================================
Predicting how the brain responds to an image is a long-standing goal of computational neuroscience, and generative models now make it possible to synthesize such responses at scale. Models that predict brain activity for new images enable in-silico experiments before new data are recorded, saving time and cost \cite{Doerig2023NeuroconnectionistResearchProgramme,Gifford2026ResourceEncodingModels,Gifford2025SilicoDiscoveryRepresentationala}. The same synthetic responses can serve as training data for decoding visual information from brain activity \cite{Mathis2024DecodingBrainNeural,Benchetrit2026BoostingBraintoImageDecoding}, which is particularly valuable for imbalanced datasets and clinical cohorts in which recordings are scarce \cite{Martins2023DataAugmentationEffects,Jia2024AssessingPotentialData}. In the longer term, progress in visual prostheses motivates models that capture how naturalistic stimuli are represented in neural activity \cite{Chen2020ShapePerceptionHighchannelcounta,Fernandez2021VisualPerceptsEvoked}. Each of these applications depends on the same property: a synthetic response is only useful if it carries information about the stimulus that evoked it.

Generative models reproduce measured brain activity with increasing accuracy, most prominently in fMRI \cite{dAscoli2025TRIBETRImodalBrain,dAscoli2026FoundationModelVision,Beliy2024WisdomCrowdBrains,Yu2025MetaLearningInContextTransformer,Mai2026NeuroFlowUnifiedVisual}, where TRIBE predicts responses to video, audio and language across diverse stimuli and participants \cite{dAscoli2026FoundationModelVision}. Electroencephalography (EEG) has followed, and several recent models generate visually evoked EEG responses to natural images \cite{Gifford2026ResourceEncodingModels,Santos-Mayo2026Concept2BrainAIModel,Li2026EveryBrainGenerateEEG,Xu2026ImagetoBrainSignalGeneration,Xu2026ViBEVisualtoMEEG}. EEG is an attractive target for these applications because it is non-invasive and resolves visual processing at the millisecond scale.

This temporal precision comes at the cost of a low signal-to-noise ratio, and EEG responses vary strongly across repetitions of the same image and across individuals \cite{Cohen2017WhereDoesEEG,Gifford2022LargeRichEEG}. Generative EEG models are therefore usually evaluated on trial averages, by comparing the predicted response with the event-related potential (ERP) of repeated presentations \cite{Gifford2026ResourceEncodingModels,Santos-Mayo2026Concept2BrainAIModel,Gramfort2013MEGEEGData}. More recent work also compares single synthetic and recorded trials in their variability and in their temporal, spectral and spatial structure \cite{Wang2026LetEEGModels,Liu2026NotAllEEGMoments}. Both evaluations measure how closely synthetic EEG resembles recorded EEG. Neither tests whether the synthetic response still identifies the image it was generated for, and a response can match the average waveform of visual stimuli while carrying little of what distinguishes one image from another.

We therefore evaluate generative EEG models by the stimulus information their responses retain, measured with the same tools that read images from real brain activity. EEG-to-image decoders built on pretrained EEG foundation models such as LaBraM \cite{Jiang2024LargeBrainModel} and REVE \cite{Ouahidi2025REVEFoundationModel} capture non-linear image features in single trials that averaged waveforms and linear readouts do not reveal. We apply them in two complementary directions \cite{Esteban2017RealvaluedMedicalTime}. A decoder trained on real EEG should recognize the image in a synthetic response, and a decoder trained only on synthetic responses should recognize the image in real EEG. Applied to recent generators, these tests show that close agreement with recorded signal statistics does not imply that stimulus information is preserved.

Building on this evaluation, we propose \textbf{Decoder-Calibrated Flow matching} (DeCaF), an image- and subject-conditioned flow-matching transformer that samples multi-channel EEG trials. Its key idea is to use a frozen EEG-to-image decoder as a training signal for the generator. This matters more for EEG than for images, because the image-dependent part of a trial is small compared with ongoing activity, so a reconstruction loss can be minimized while largely ignoring it. At intermediate steps of the flow, DeCaF compares its estimate of the clean trial with the recorded trial in the feature space of this decoder, which steers generation towards responses from which the image remains recoverable. The calibration leaves sampling unchanged and only adds the frozen decoder to the training objective.

Our contributions are:
\begin{itemize}
    \item \textbf{A stimulus-information evaluation} for generative EEG models that measures image retrieval from synthetic EEG and the transfer of synthetic-trained decoders to real EEG, alongside standard signal-fidelity metrics.
    \item \textbf{Evidence that signal fidelity and stimulus information diverge.} On THINGS-EEG2, generators with high waveform correlation or matched spectra can carry little image-specific information, and decoders trained on the published baselines stay close to chance on real EEG.
    \item \textbf{DeCaF}, an image-to-EEG flow-matching model calibrated by a frozen EEG decoder. It achieves the highest retrieval in both directions among the tested generators together with the lowest TS-FID to recorded single trials.
    \item \textbf{A data augmentation study} showing that DeCaF trials improve EEG-to-image decoding of real brain activity, raising averaged top-5 retrieval from 71.8\% to 82.6\% with extra repetitions of training images and improving single-trial retrieval with images of new concepts.
\end{itemize}

\begin{figure*}[t]
    \centering
    \includegraphics[width=0.95\textwidth]{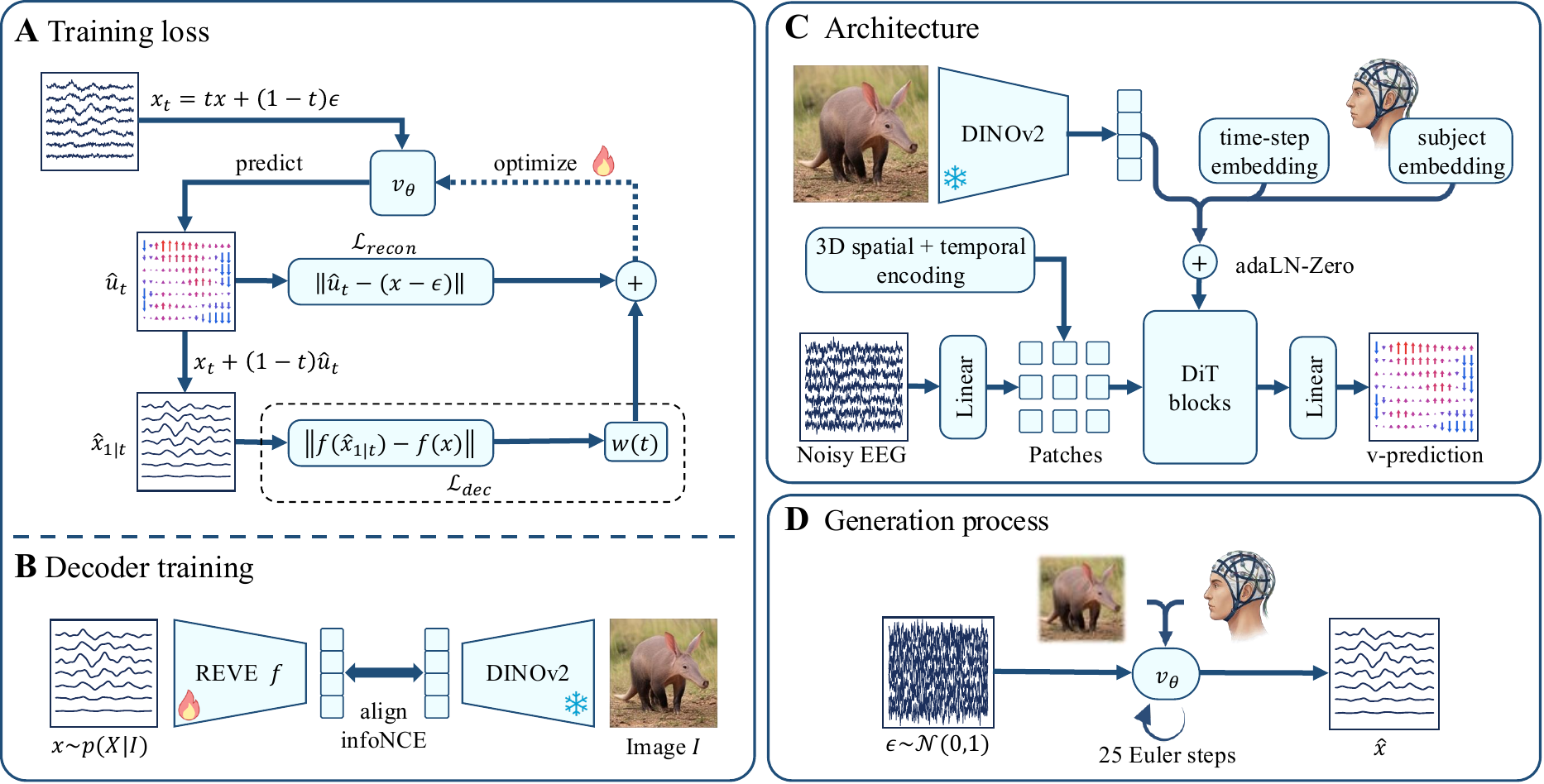}
    \caption{\textbf{Overview of DeCaF.} (A) The EEG generation loss composed of $\mathcal{L}_\text{recon}$ (\Cref{eq:CFM_loss}) and the decoder loss $\mathcal{L}_\text{dec}$ (\Cref{eq:dec}) which compares the one-step estimate $\hat{x}_{1|t}$ with the recorded trial $x$ in the feature space of a frozen decoder $f$ weighted by $w(t)$ based on the flow time. (B) $f$ is REVE, aligned to frozen DINOv2 image features with InfoNCE. (C) The diffusion transformer predicts the velocity of a noisy EEG trial, conditioned on DINOv2 features, flow time and subject. (D) Generation integrates $v_\theta$ from noise to a synthetic trial $\hat{x}$.}
    \label{fig:overview}
\end{figure*}

% =========================================================================
\section{Related work}
\label{sec:related}
% =========================================================================

Visual neural encoding tests whether image features can predict neural responses, while neural decoding aims to recover the information about the stimulus from those responses. Generative EEG models must satisfy both demands: synthetic trials should resemble recorded signals without losing the identity of the image that evoked them. Global signal fidelity alone cannot establish this stimulus-specific fidelity.

\textbf{Neural decoding} asks what can be recovered about a stimulus from its neural response. For vision, decoders aim to identify the presented image among candidate images or reconstruct its visual content, providing a test of the information present in a trial. NICE \cite{Song2024DecodingNaturalImages}, ATM \cite{Li2024VisualDecodingReconstruction}, UBP \cite{Wu2025BridgingVisionBrainGap}, and NeuroBridge \cite{Zhang2025NeuroBridgeBioInspiredSelfSupervised} align EEG with visual representations to support retrieval or reconstruction. A complementary approach first learns EEG features on a variety of tasks before being fine-tuned to the target task. These EEG foundation models such as REVE \cite{Ouahidi2025REVEFoundationModel}, LaBraM \cite{Jiang2024LargeBrainModel}, and LUNA \cite{Doner2025LUNAEfficientTopologyAgnostic} often perform better than standard decoders trained from scratch \cite{King2026NeuralSetHighPerformingPython}. We use REVE to guide DeCaF during training and a separate LaBraM-based decoder to evaluate its outputs.

\textbf{Neural encoding} works in the opposite direction: predict how the brain response to external stimuli, like images, to understand the stimulus-dependent structure and the variability of neural activity. BERG maps visual features to predicted average evoked responses with a linear readout \cite{Gifford2026ResourceEncodingModels}. Concept2Brain (C2B) learns a participant-conditioned neural latent from single trials and predicts regularized, ERP-like responses \cite{Santos-Mayo2026Concept2BrainAIModel}. EveryBrain incorporates subject identity into an image-to-EEG latent predictor \cite{Li2026EveryBrainGenerateEEG}. Image-to-Brain uses a diffusion transformer conditioned on image and text features to generate visual MEG and EEG responses \cite{Xu2026ImagetoBrainSignalGeneration}. ViBE instead learns a spatio-temporal M/EEG latent space with a VAE and aligns image features with it \cite{Xu2026ViBEVisualtoMEEG}. These methods are evaluated mainly by waveform agreement with recorded responses, leaving open whether their outputs also preserve the stimulus. Our analysis compares results only on methods with published code.

\textbf{EEG generation} models EEG windows conditioned on a stimulus, participant or recording class. EEG2Vec samples participant- and emotion-conditioned signals \cite{Bethge2022EEG2VecLearningAffective}. JET uses class-conditioned flow matching with spectral, temporal, and statistical constraints \cite{Wang2026LetEEGModels}. Position-adaptive flow matching varies the transport schedule across channels and patches \cite{Liu2026NotAllEEGMoments}. These models assess signal statistics and classification utility, but do not establish whether a generated trial preserves the identity of a particular stimulus.

\textbf{Denoising regularization} aims to optimize properties of the target domain that reconstruction losses may miss and has been studied mainly in image generation. Prior approaches improve the latent autoencoder \cite{Yao2025ReconstructionVsGeneration,Zheng2025DiffusionTransformersRepresentation}, align intermediate denoiser features with a frozen visual encoder \cite{Yu2025RepresentationAlignmentGeneration}, or fine-tune the generator against a frozen reward model \cite{Xu2023ImageRewardLearningEvaluating,Clark2024DirectlyFineTuningDiffusion}.
Most relevant to this work are REPA \cite{Yu2025RepresentationAlignmentGeneration}, which aligns denoiser hidden states with frozen DINOv2 features of the clean image, and ControlNet++ \cite{Li2024ControlNetImprovingConditional}, which applies a reward model to the one-step image estimate to penalize deviations from the condition. Related approaches use frozen networks to compare one-step image estimates with the target to improve perceptual quality \cite{Berrada2025BoostingLatentDiffusion,Ma2026PixelGenImprovingPixel}. These losses are applied near the clean end of denoising, where the estimate has sufficient structure \cite{Ma2026PixelGenImprovingPixel}.
DeCaF applies such a loss with a frozen EEG decoder, and our contribution lies in transferring it to neural recordings, where the image information is a small component under large unrelated variability, together with an evaluation and noise-matched baselines that isolate its effect.

% =========================================================================
\section{Method}
\label{sec:method}
% =========================================================================

In DeCaF, frozen visual features and a learned subject embedding condition a diffusion transformer over spatio-temporal EEG patches (\Cref{fig:overview}~C), which is trained with conditional flow matching and calibrated against a frozen neural decoder (\Cref{fig:overview}~A, B).

\begin{figure*}[t]
    \centering
    \begin{subfigure}{0.49\textwidth}
        \centering
        \includegraphics[width=0.95\linewidth]{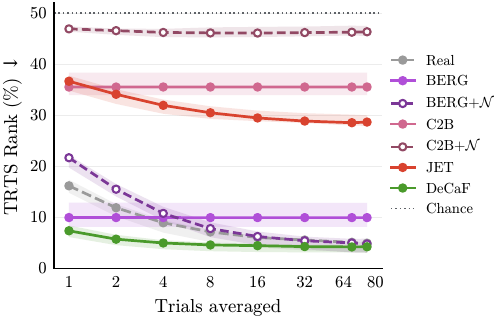}
        \caption{TRTS: Does synthetic EEG preserve the stimulus?}
        \label{fig:trts-k-a}
    \end{subfigure}\hfill
    \begin{subfigure}{0.49\textwidth}
        \centering
        \includegraphics[width=0.95\linewidth]{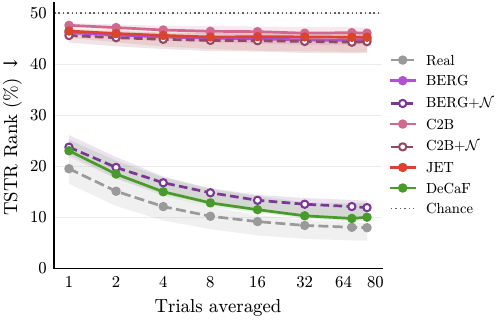}
        \caption{TSTR: Can synthetic EEG replace real EEG in training?}
        \label{fig:trts-k-b}
    \end{subfigure}
    \caption{\textbf{Retrieval versus trial averaging.} Mean relative rank against the number $k$ of averaged decoder embeddings, for TRTS (a) and TSTR (b). Lines show subject medians and bands the interquartile range. DeCaF ranks best at every $k$ and follows the real curve in TSTR. Deterministic generators BERG and C2B return a flat curve by design.}
    \label{fig:trts-k}
\end{figure*}

\subsection{Problem formulation}
Let $I$ be an image stimulus presented to a subject $s$. Let $x \in \mathbb{R}^{C \times T}$ represent the recorded EEG response over $T$ time steps across $C$ channels. Because repeated presentations of the same image evoke different responses, we treat $x$ as a sample from a conditional distribution $q(x|I, s)$. Our goal is to train a generative encoding model $p_\theta$ from which synthetic trials $\hat{x} \in \mathbb{R}^{C \times T}$ can be drawn repeatedly for the same image and subject, $\hat{x} \sim p_\theta (x|I, s)$.

\subsection{Architecture}
We use conditional flow matching to learn a velocity field $v_\theta$ that iteratively transforms noise into a synthetic EEG trial conditioned on the image and subject identity \cite{Lipman2023FlowMatchingGenerative,Liu2022FlowStraightFast}. Let $x$ be a recorded trial, $\varepsilon \sim \mathcal{N}(0, I)$ an independent noise sample, and $z = (z_I, z_S)$ the image and subject conditions. During training we draw a flow time $t \sim \mathcal{U}(0, 1)$ and construct the noisy trial $x_t$ and the target velocity $u$ as
\begin{equation}
    x_t = t x + (1-t) \varepsilon, \quad u = \frac{d x_t}{d t} = x - \varepsilon .
\end{equation}
Here $t = 0$ is noise and $t = 1$ is data. Sampling integrates forward in time, $\hat{x}_{t + \Delta t} = \hat{x}_t + \Delta t \, v_\theta (\hat{x}_t, t, z)$ (\Cref{fig:overview}~D). We minimize the mean absolute velocity error,
\begin{equation}
    \mathcal{L}_\text{recon} = \mathbb{E}_{x, \varepsilon, t} \|v_\theta (x_t, t, z) - u\|_1,
    \label{eq:CFM_loss}
\end{equation}
which limits the influence of large single-trial deviations relative to squared error.
Following JET \cite{Wang2026LetEEGModels}, regressing towards the conditional median trades an exact match of the data distribution for robustness to artifacts.

\textbf{Flow matching as trial reconstruction.} Because the flow path is linear, the clean trial can be recovered from any point on it, $x = x_t + (1-t) u$. Replacing $u$ with the network's prediction gives a one-step estimate of the trial \cite{Li2026BackBasicsLet}, equivalent to a single Euler step from $t$ to $1$,
\begin{equation}
    \hat{x}_{1|t} = x_t + (1-t) v_\theta (x_t, t, z) .
    \label{eq:one-step}
\end{equation}
Subtracting the two expressions gives $\hat{x}_{1|t} - x = (1-t)(v_\theta (x_t, t, z) - u)$, so \Cref{eq:CFM_loss} can be rewritten as
\begin{equation}
    \mathcal{L}_\text{recon} = \mathbb{E}_{x, \varepsilon, t} \frac{1}{1-t} \|\hat{x}_{1|t} - x\|_1 .
    \label{eq:recon_x}
\end{equation}
Flow matching therefore compares the estimate $\hat{x}_{1|t}$ with the recorded trial $x$ in EEG signal space and a time weighting that emphasizes the clean end of the flow.

\textbf{Decoder calibration.} EEG trials are dominated by image-independent variability, so a denoiser can lower $\mathcal{L}_\text{recon}$ by matching that variability while neglecting the small image-dependent component. DeCaF therefore keeps the estimate $\hat{x}_{1|t}$ and the target $x$ of \Cref{eq:recon_x}, but measures their distance in the feature space of a frozen neural decoder $f$ that reads image information from EEG (\Cref{fig:overview}~A),
\begin{equation}
    \mathcal{L}_\text{dec} = \mathbb{E}_{x, \varepsilon, t} w(t) \|f(\hat{x}_{1|t}) - f(x)\|_2^2 .
    \label{eq:dec}
\end{equation}
As $f$, we fine-tune REVE \cite{Ouahidi2025REVEFoundationModel} for image retrieval on EEG in the same way as \cite{Li2024VisualDecodingReconstruction,Song2024DecodingNaturalImages} (\Cref{fig:overview}~B) and use its frozen mean-pooled last hidden features $h = f(x)$.

\begin{figure}[t]
    \centering
    \includegraphics[width=\linewidth]{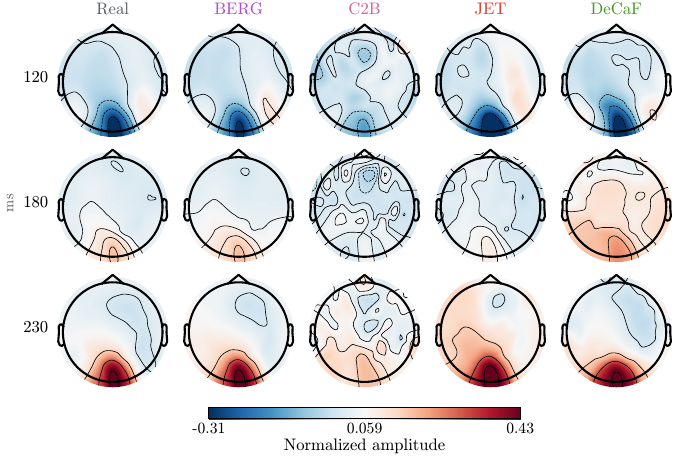}
    \caption{\textbf{Evoked topographies} at the N1 (120 ms), an intermediate peak (180 ms) and the P2 (230 ms). Grand averages over repetitions, images and subjects share one colour scale. All models reproduce the posterior N1 and P2 peaks, C2B with strongly reduced amplitude.}
    \label{fig:topo}
\end{figure}

Similar to \cite{Ma2026PixelGenImprovingPixel}, a weighting $w(t)$ emphasizes the later stages of the flow, since early one-step estimates approach the average of many possible trials and carry little structure of the condition. We set $w(t) = t$ for $t \geq t_\text{min}$ and $w(t) = 0$ otherwise. The total training loss is
\begin{equation}
    \mathcal{L}_\text{total} = \mathcal{L}_\text{recon} + \lambda_\text{dec} \mathcal{L}_\text{dec},
\end{equation}
with $\lambda_\text{dec} = 0.01$ and $t_\text{min} = 0.2$. Training details are given in \Cref{sec:training}.

The architecture for $v_\theta$ is based on the diffusion transformer (DiT) with adaLN-Zero conditioning \cite{Peebles2023ScalableDiffusionModels} (\Cref{fig:overview}~C). Each channel of $x_t$ is cut into 5 patches of 200ms (40 samples) resulting in $P = 5C = 315$ tokens. Every patch is projected linearly to a token of width $D$. The position of a token is encoded from the 3D scalp coordinates of its electrode and the latency of its patch through Fourier features in the spirit of REVE \cite{Ouahidi2025REVEFoundationModel}, so that electrode identity is a function of location rather than a learned index. The image condition $z_I$ is the frozen mean-pooled DINOv2 embedding of the image stimulus \cite{Oquab2024DINOv2LearningRobust} and passed through a MLP. It is summed with a learned subject embedding $z_S$ and a flow-time embedding into one vector that modulates every block through adaptive layer normalization. A final modulated linear layer maps each token back to its patch.

\textbf{Classifier-free guidance (CFG)} strengthens conditioning at inference. We learn a null condition $\varnothing$ by condition dropout and combine the velocities,
\begin{equation}
    \hat{v}_{\theta,z} = v_{\theta,\varnothing} + w_g \left(v_{\theta,z} - v_{\theta,\varnothing}\right),
\end{equation}
where $w_g$ is the guidance weight set to $3.5$ as a trade-off between fidelity and stimulus adherence (\Cref{sec:ablations}).

% =========================================================================
\section{Experimental setup}
\label{sec:setup}
% =========================================================================

We evaluate all models on image concepts withheld from training.
\label{sec:data}

\textbf{Data.} We use THINGS-EEG2 \cite{Gifford2022LargeRichEEG}. Ten subjects viewed images in rapid serial visual presentation (RSVP) with a stimulus onset asynchrony of 200 ms while their EEG was recorded with a 64-channel 10--10 EASYCAP ($C=63$ recording channels). Each recorded window therefore also contains responses to the neighbouring images, which a generator has to reproduce as image-unrelated variability. Training contains 16,540 images (10 per concept) per subject, each repeated four times. The test partition contains 200 images (one per concept), each repeated 80 times. We split the 200 held-out concepts into 100-image validation and test halves, so that hyperparameter and model selection, including the ablations, never see test concepts. Retrieval is consequently 100-way rather than the 200-way protocol of prior decoders.

We apply a fixed preprocessing chain of 50 Hz notch and 1--75 Hz band-pass filtering, resampling to 200 Hz, and per-channel robust scaling fitted per session. Baseline-corrected epochs span $-200$ ms to $800$ ms ($C=63$, $T=200$) and are clamped at 20 standardized units.

\textbf{Baselines.} We compare DeCaF against three state-of-the-art encoders with publicly available code. BERG is a per-subject linear feature-to-EEG readout \cite{Gifford2026ResourceEncodingModels}. Concept2Brain (C2B) is a participant-conditioned VAE with a latent regressor \cite{Santos-Mayo2026Concept2BrainAIModel}. JET is a flow-matching transformer \cite{Wang2026LetEEGModels}, whose class embedding we replace with the conditioning of DeCaF. For a fair comparison, JET is sampled like DeCaF with $w_g = 3.5$ and 25 Euler steps, and all conditioned models are trained jointly on all subjects. BERG and C2B predict average evoked responses and return the same output for every repetition, whereas JET and DeCaF generate individual trials with trial-to-trial variability. To separate the stimulus information of a model from its variability, BERG+$\mathcal{N}$ and C2B+$\mathcal{N}$ add zero-mean Gaussian noise to each prediction, drawn independently for every synthetic trial with the per-subject spatio-temporal covariance of the training residuals.

\begin{table*}[t]
    \caption{\textbf{Signal fidelity and stimulus information}, mean $\pm$ standard deviation across subjects. $r$ correlates repetition-averaged responses and TS-FID compares spectral distributions of single trials. TRTS and TSTR give top-5 retrieval (\%) among the 100 test images for single trials ($k = 1$) and 80 averaged repetitions ($k = 80$), with chance at 5\%. \textsuperscript{\dag}Real reference. TS-FID compares two disjoint halves of 40 test repetitions per image and subject. TRTS and TSTR decoders are trained on all real training images and on the matching half. Only DeCaF combines high TRTS and TSTR with the lowest TS-FID.}
    \label{tab:main}
    \centering
    \footnotesize
    \begin{tabular*}{\textwidth}{@{\extracolsep{\fill}}lcccccc@{}}
        \toprule
        \multirow{2}{*}{Model} & \multirow{2}{*}{$r$ $\uparrow$} & \multirow{2}{*}{TS-FID $\downarrow$} & \multicolumn{2}{c}{TRTS top-5 (\%) $\uparrow$} & \multicolumn{2}{c}{TSTR top-5 (\%) $\uparrow$} \\
        \cmidrule(lr){4-5} \cmidrule(l){6-7}
        & & & $k = 1$ & $k = 80$ & $k = 1$ & $k = 80$ \\
        \midrule
        Real (TRTR)\textsuperscript{\dag} & \textcolor[gray]{0.63}{n/a} & 0.501 $\pm$ 0.13 & 36.9 $\pm$ 6.1 & 71.8 $\pm$ 8.0 & 30.1 $\pm$ 6.0 & 58.3 $\pm$ 11 \\
        \midrule[0.3pt]
        BERG & \textbf{0.585} $\pm$ 0.091 & 64.8 $\pm$ 13 & \underline{47.0} $\pm$ 14 & 47.0 $\pm$ 14 & 6.29 $\pm$ 0.38 & 7.60 $\pm$ 1.6 \\
        BERG+$\mathcal{N}$ & 0.442 $\pm$ 0.099 & \underline{4.46} $\pm$ 1.9 & 28.5 $\pm$ 4.3 & \underline{73.8} $\pm$ 9.9 & \underline{23.7} $\pm$ 4.5 & \underline{44.7} $\pm$ 10 \\
        C2B & \underline{0.522} $\pm$ 0.089 & 87.1 $\pm$ 16 & 12.1 $\pm$ 4.1 & 12.1 $\pm$ 4.1 & 5.64 $\pm$ 0.25 & 6.90 $\pm$ 1.8 \\
        C2B+$\mathcal{N}$ & 0.362 $\pm$ 0.098 & 4.54 $\pm$ 1.9 & 6.08 $\pm$ 0.34 & 6.70 $\pm$ 1.8 & 6.65 $\pm$ 0.77 & 6.40 $\pm$ 1.8 \\
        JET & 0.388 $\pm$ 0.075 & 9.80 $\pm$ 4.6 & 10.5 $\pm$ 0.75 & 13.8 $\pm$ 0.63 & 6.11 $\pm$ 0.60 & 6.60 $\pm$ 1.3 \\
        \textbf{DeCaF} & 0.430 $\pm$ 0.086 & \textbf{2.44} $\pm$ 1.3 & \textbf{59.7} $\pm$ 7.5 & \textbf{75.2} $\pm$ 6.3 & \textbf{25.3} $\pm$ 3.3 & \textbf{49.3} $\pm$ 5.1 \\
        \bottomrule
    \end{tabular*}
\end{table*}

\begin{figure}[t]
    \centering
    \includegraphics[width=\linewidth]{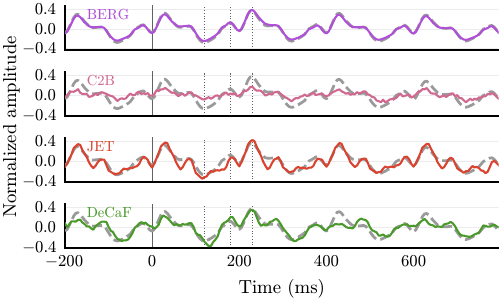}
    \caption{\textbf{Evoked response at Oz}, averaged as in \Cref{fig:topo}. Each panel overlays one model on the real response (dashed). The solid vertical line marks stimulus onset and the dotted lines the latencies of \Cref{fig:topo}. DeCaF reproduces the real waveform with a slightly later and stronger N1.}
    \label{fig:oz}
\end{figure}

\textbf{Signal fidelity.} For each subject, $x_{i,j,c,t}$ and $\hat{x}_{i,j,c,t}$ are real and synthetic responses indexed by image, repetition, channel and timestep. We report two standard measures of how closely synthetic EEG resembles recorded EEG. The Pearson correlation $\rho$ between repetition-averaged real and synthetic responses follows prior EEG encoders \cite{Santos-Mayo2026Concept2BrainAIModel,Li2026EveryBrainGenerateEEG,Xu2026ImagetoBrainSignalGeneration},
\begin{equation}
    r = \frac{1}{N} \sum_{i=1}^{N} \rho_{c,t} \left(\frac{1}{R} \sum_{j=1}^{R} x_{i,j,c,t}, \frac{1}{R} \sum_{j=1}^{R} \hat{x}_{i,j,c,t}\right)
\end{equation}
which pools all channels and timepoints of each image before averaging over images.

\begin{figure*}[t]
    \centering
    \includegraphics[width=\textwidth]{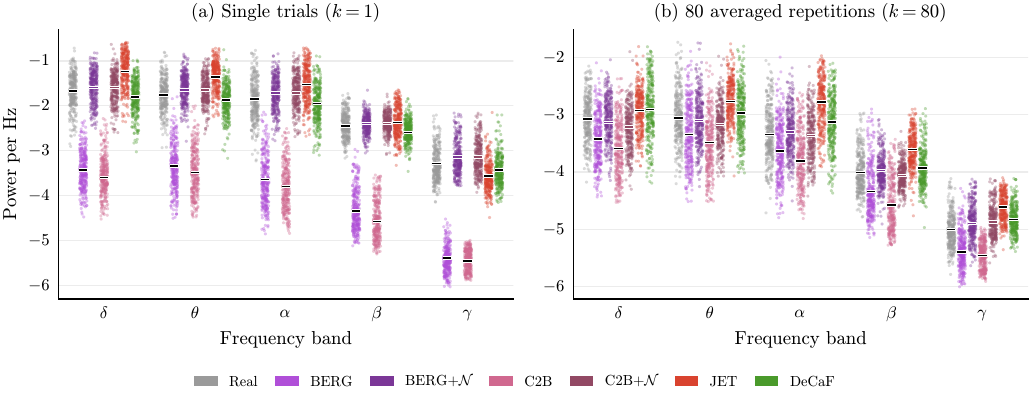}
    \caption{\textbf{Band-power distributions} for single trials (a) and after averaging repetitions in signal space (b). Each cloud pools the $\log_{10}$ power per Hz of all trials, channels and subjects in one frequency band, and black bars mark the means. BERG+$\mathcal{N}$ and C2B+$\mathcal{N}$ match the real spectrum through noise fitted to the recorded trials. Of the other generators, DeCaF matches it most closely.}
    \label{fig:bandpower}
\end{figure*}

TS-FID compares the distributions of single real and synthetic trials following JET \cite{Wang2026LetEEGModels}. Each trial is mapped to its magnitude spectrum, channels are average-pooled into four spatial bins, and the log-transformed values are standardized per trial to a 200-dimensional feature. The score is the Fr\'echet distance between Gaussians fitted to the real and synthetic features \cite{Heusel2018GANsTrainedTwo},
\begin{equation}
    \begin{split}
        \text{TS-FID} = {} & \|\mu_x - \mu_{\hat{x}}\|^2 \\
        & + \text{Tr}\left(\Sigma_x + \Sigma_{\hat{x}} - 2 \left(\Sigma_x \Sigma_{\hat{x}}\right)^{1/2}\right).
    \end{split}
\end{equation}
We further compare grand-average topographic maps and band-power distributions for individual responses and repetition-averaged waveforms (\Cref{sec:fidelity}).

\textbf{Stimulus information.} We embed trials with a LaBraM decoder \cite{Jiang2024LargeBrainModel} trained for image retrieval against CLIP-ViT-H image embeddings \cite{AlecRadford2021LearningTransferableVisual}. Both the evaluation network and its image space thus differ from the REVE decoder and the DINOv2 features that DeCaF uses for calibration and conditioning, so DeCaF cannot directly optimize the evaluation.
We average the decoder embeddings across $k$ repetitions of an image and rank the 100 candidate images of the test gallery by cosine similarity. We report top-5 accuracy (chance 5\%) at $k = 1$ and $k = 80$, and the mean relative rank, the rank of the seen image divided by the gallery size and averaged over test images (chance 50\%). Lower is better.

\textbf{TRTS} (train-on-real/test-on-synthetic) asks whether a decoder trained on real EEG recognizes the image in synthetic responses, and thus whether these responses carry image-specific information in the form found in recorded EEG. \textbf{TSTR} (train-on-synthetic/test-on-real) asks the converse question of whether a decoder trained only on synthetic responses recognizes the image in real EEG. This additionally requires the synthetic trials to cover the trial-to-trial variability of recordings, so a deterministic encoder can score well on TRTS and still fail on TSTR. Train-on-real/test-on-real (TRTR) gives the reference for how well real EEG can be decoded \cite{Esteban2017RealvaluedMedicalTime}. Decoder architecture, optimization budget and gallery are fixed across generators. For TSTR, each generator synthesizes the trials of one half of the training images, and the real reference is trained on the recorded trials of the same half. No generator or decoder sees the test images during training.

{\widowpenalties 5 10000 10000 10000 10000 0\relax
\textbf{Augmentation.} We test whether synthetic trials improve a decoder of real EEG in two experiments. In the \emph{THINGS experiment}, each generator adds four synthetic repetitions to each of the 8,270 training images of the TSTR half, which doubles their repetitions from four to eight. In the \emph{ImageNet experiment}, it adds four trials for each of 12,630 ImageNet images \cite{Deng2009ImageNetLargescaleHierarchical} of concepts disjoint from THINGS-EEG2, excluding every WordNet category that matches, generalizes or specializes a THINGS concept. We train the LaBraM decoder of TRTR on all real training trials plus the synthetic trials (\Cref{sec:aug-details}) and compare it with the same decoder trained on real EEG alone, by top-5 retrieval and rank on the real test EEG. Comparisons are paired across subjects with the exact two-sided Wilcoxon signed-rank test (*: $p < 0.05$, **: $p < 0.01$, uncorrected). Corrected for the twelve generator-experiment comparisons per metric and $k$ (Bonferroni, $p < 0.0042$), the gain of DeCaF on THINGS after averaging remains significant, whereas that of BERG+$\mathcal{N}$ does not.\par}

% =========================================================================
\section{Results}
\label{sec:results}
% =========================================================================

\begin{figure}[t]
    \centering
    \includegraphics[width=\linewidth]{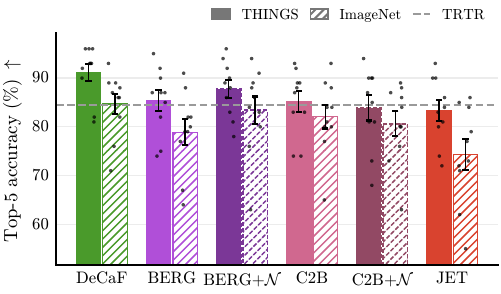}
    \caption{\textbf{Augmentation with DINOv2-target decoders} after averaging 80 repetitions. Solid bars add THINGS repetitions, hatched bars ImageNet images, and the dashed line marks the real-only decoder. As for CLIP targets, DeCaF and BERG+$\mathcal{N}$ significantly improve THINGS retrieval, DeCaF by twice the margin (+6.8 vs +3.3 points), and no generator significantly improves ImageNet retrieval.}
    \label{fig:augmentation}
\end{figure}

\begin{table}[t]
    \caption{\textbf{Objective ablation of DeCaF} on the validation set and metrics over all subjects. Removing the decoder loss sharply reduces stimulus retention. MSE improves signal fidelity but lowers TRTS. Best value in bold.}
    \label{tab:objective-ablation}
    \centering
    \footnotesize
    \setlength{\tabcolsep}{2pt}
    \begin{tabular*}{\linewidth}{@{\extracolsep{\fill}}llcccc@{}}
        \toprule
        \multirow{2}{*}{$\mathcal{L}_\text{recon}$} & \multirow{2}{*}{$\mathcal{L}_\text{dec}$} & \multirow{2}{*}{$r$ $\uparrow$} & \multirow{2}{*}{TS-FID $\downarrow$} & \multicolumn{2}{c}{TRTS} \\
        \cmidrule(l){5-6}
        & & & & $k=1$ $\uparrow$ & $k=80$ $\uparrow$ \\
        \midrule
        L1 & \cmark & 0.429 $\pm$ 0.083 & 2.50 $\pm$ 1.3 & \textbf{62.7} $\pm$ 7.6 & \textbf{80.2} $\pm$ 9.0 \\
        MSE & \cmark & 0.444 $\pm$ 0.086 & \textbf{1.96} $\pm$ 0.85 & 60.2 $\pm$ 7.3 & 77.5 $\pm$ 7.9 \\
        L1 & \xmark & \textbf{0.464} $\pm$ 0.079 & 2.36 $\pm$ 1.5 & 34.4 $\pm$ 3.3 & 49.5 $\pm$ 6.2 \\
        \bottomrule
    \end{tabular*}
\end{table}

% Shared header and real-only row of the two augmentation sub-tables
\newcommand{\augtablehead}{%
    \toprule
    \multirow{2}{*}{Generator} & \multicolumn{2}{c}{$k = 1$} & \multicolumn{2}{c}{$k = 80$} \\
    \cmidrule(lr){2-3} \cmidrule(l){4-5}
    & Top-5 (\%) $\uparrow$ & Rank (\%) $\downarrow$ & Top-5 (\%) $\uparrow$ & Rank (\%) $\downarrow$ \\
    \midrule
    Real only & 36.9 $\pm$ 6.1 & 15.9 & 71.8 $\pm$ 8.0 & 4.61 \\
    \midrule[0.3pt]
}

\begin{table*}[t]
    \caption{\textbf{Data augmentation.} Top-5 retrieval (mean $\pm$ standard deviation across subjects) and mean relative rank on real test EEG for CLIP-target decoders trained on real plus synthetic trials. (a) adds synthetic repetitions of THINGS training images, (b) synthetic responses to ImageNet images of new concepts. *: $p < 0.05$ and **: $p < 0.01$ against real-only training (uncorrected). Best generator in bold, second underlined. DeCaF is best in every column. Only BERG+$\mathcal{N}$ also improves averaged THINGS retrieval significantly.}
    \label{tab:augmentation}
    \centering
    \captionsetup[subtable]{font=small,skip=4pt}
    \begin{subtable}[t]{0.49\textwidth}
        \caption{THINGS, extra repetitions of training images}
        \label{tab:augmentation-things}
        \footnotesize
        \begin{tabular*}{\linewidth}{@{\extracolsep{\fill}}lcccc@{}}
            \augtablehead
            BERG & 37.7 $\pm$ 6.4** & 15.7 & 74.4 $\pm$ 9.2 & 4.33 \\
            BERG+$\mathcal{N}$ & \underline{40.4} $\pm$ 6.5** & \underline{14.2}** & \underline{75.8} $\pm$ 8.0* & \underline{3.84}** \\
            C2B & 37.4 $\pm$ 6.2 & 15.6 & 73.9 $\pm$ 8.6 & 4.39 \\
            C2B+$\mathcal{N}$ & 36.7 $\pm$ 6.2 & 16.0 & 71.5 $\pm$ 11 & 4.71 \\
            JET & 35.1 $\pm$ 6.2** & 16.7** & 68.8 $\pm$ 10 & 5.35* \\
            \textbf{DeCaF} & \textbf{43.3} $\pm$ 6.4** & \textbf{13.3}** & \textbf{82.6} $\pm$ 5.9** & \textbf{2.89}** \\
            \bottomrule
        \end{tabular*}
    \end{subtable}\hfill
    \begin{subtable}[t]{0.49\textwidth}
        \caption{ImageNet, new images of disjoint concepts}
        \label{tab:augmentation-imagenet}
        \footnotesize
        \begin{tabular*}{\linewidth}{@{\extracolsep{\fill}}lcccc@{}}
            \augtablehead
            BERG & 36.7 $\pm$ 5.9 & 16.4** & 67.0 $\pm$ 7.9 & 6.31** \\
            BERG+$\mathcal{N}$ & \underline{38.1} $\pm$ 5.7** & \underline{15.9} & \underline{71.0} $\pm$ 10 & \underline{5.17} \\
            C2B & 36.1 $\pm$ 6.1 & 16.8** & 65.0 $\pm$ 7.7** & 6.89** \\
            C2B+$\mathcal{N}$ & 36.3 $\pm$ 6.7 & 16.6** & 68.0 $\pm$ 10 & 6.37** \\
            JET & 35.0 $\pm$ 6.2** & 17.4** & 63.2 $\pm$ 9.1** & 7.35** \\
            \textbf{DeCaF} & \textbf{40.8} $\pm$ 5.6** & \textbf{14.7}** & \textbf{72.6} $\pm$ 7.4 & \textbf{4.77} \\
            \bottomrule
        \end{tabular*}
    \end{subtable}
\end{table*}

\Cref{tab:main} summarizes signal fidelity and stimulus information for the four encoders and the two noise baselines.

\subsection{Encoded stimulus information}
\label{sec:stim-info}

On signal fidelity, BERG and C2B give the highest waveform correlation, as expected for models that predict the average response. Stimulus information tells a different story. A real-trained decoder retrieves the image from only 12.1\% of single C2B samples and 10.5\% of JET samples, close to the 5\% chance level. Their outputs resemble the evoked response but carry little of what distinguishes one image from another, and decoders trained on any of the published baselines stay close to chance on real EEG.

BERG is the notable exception. Its linear readout preserves enough image identity that a real-trained decoder identifies the image from one predicted response more often than from a real single trial. Yet BERG returns the same response for every repetition, so a decoder trained on it never sees the trial-to-trial variability of recorded EEG and fails on real trials. Adding noise with the covariance of the BERG residuals (BERG+$\mathcal{N}$) supplies this variability and raises TSTR to 23.7\% and 44.7\%. The same noise from C2B residuals leaves C2B+$\mathcal{N}$ near chance, because the C2B prediction itself carries little image information. Stimulus information and trial variability are therefore both required for synthetic EEG to train decoders of real brain activity.

DeCaF and BERG+$\mathcal{N}$ are the only generators that provide both. A single DeCaF trial is retrieved twice as often as a BERG+$\mathcal{N}$ trial (TRTS 59.7\% vs 28.5\%), and its synthetic trials train the decoder that transfers best to real EEG (\Cref{tab:main} and \Cref{fig:trts-k}). Like BERG, DeCaF is even decoded better than real single trials (36.9\%). Its trials thus express the image more strongly than recordings do, and whether this reflects a cleaner or an exaggerated stimulus signal remains open. TRTS therefore measures how readable the stimulus information is rather than whether the surrounding variability matches recordings, and we regard TSTR as the stricter test.

In TSTR, DeCaF and BERG+$\mathcal{N}$ perform on par. DeCaF is ahead on single-trial top-5 (25.3\% vs 23.7\%, 9 of 10 subjects, $p = 0.02$ uncorrected) but not after averaging or by rank, although its retrieval varies less across subjects (SD 5.1 vs 10.2 at $k = 80$). Gaussian noise around a fixed mean presents the same stimulus pattern under unstructured perturbations, whereas DeCaF samples learned variability with the spectral structure of single EEG trials, reflected in the lowest TS-FID of all models. DeCaF trials thus combine a clearly expressed stimulus pattern with diverse, EEG-like variation, from which a decoder learns at least as much as from fitted noise. Compared with the real TSTR reference (30.1\% and 58.3\%), DeCaF (25.3\% and 49.3\%) closes most of the gap from the unmodified published baselines, which stay below 8\%.

\subsection{Signal fidelity}
\label{sec:fidelity}

In the evoked responses (\Cref{fig:topo} and \Cref{fig:oz}), BERG follows the real grand average most closely. JET and DeCaF also reproduce the occipital N1 and P2 with closely matching scalp maps. DeCaF deviates mainly in timing and amplitude, with an N1 at Oz about 10 ms late and too strong and a broader posterior positivity at 180 ms, where the real map is weak. C2B keeps the real latencies but reaches only a third of the real N1 amplitude. DeCaF thus preserves the principal visual evoked response while carrying the most stimulus information.

Band power reveals what averaged waveforms hide (\Cref{fig:bandpower}). BERG and C2B lack much of the power of real single trials because they generate no trial-to-trial variability, which the fitted noise restores. JET and DeCaF recover the overall power, but DeCaF follows the real spectral profile more closely, whereas JET has too much power from delta to beta and too little in gamma. After averaging 80 repetitions, DeCaF still stays closer to the real power than JET (\Cref{sec:bandpower-details}).

\subsection{Objective ablation}
\label{sec:objective-ablation}

We ablate the training objective of DeCaF on the validation set (\Cref{tab:objective-ablation}). Each variant is sampled with the same guidance weight $w_g = 3.5$ and scored with the same per-subject LaBraM decoders as the main results, so the comparison isolates the training loss from guidance. Removing the decoder loss nearly halves single-trial TRTS, from 62.7\% to 34.4\%, while $r$ and TS-FID change little. Velocity fitting alone thus reproduces the signal statistics, and the decoder loss supplies the image-specific component. Replacing L1 with MSE changes retrieval by only 2.5 points and gives the lowest TS-FID. Classifier-free guidance strengthens the image condition further, raising single-trial TRTS from 26.9\% without guidance to 62.7\% at $w_g = 3.5$ at an unchanged TS-FID (\Cref{sec:ablations}).

\subsection{Synthetic data augmentation}
\label{sec:augmentation}

Added to all real training trials, DeCaF trials for the THINGS training images raise averaged top-5 retrieval on real test EEG from 71.8\% to 82.6\% (\Cref{tab:augmentation}). Of the baselines, only BERG+$\mathcal{N}$ improves averaged retrieval significantly, by 4.0 points against 10.8 for DeCaF. JET and the remaining baselines leave averaged retrieval unchanged or lower it, so samples that lack stimulus information or trial variability dilute the real training signal rather than adding to it. The same ranking holds for DINOv2-target decoders (\Cref{fig:augmentation}).

Responses to new concepts pose a harder test, because the generator must extrapolate beyond the images it was trained on. With synthetic trials for ImageNet images of concepts disjoint from THINGS, DeCaF improves single-trial retrieval from 36.9\% to 40.8\%, while averaged retrieval stays at the real-only level (72.6\% vs 71.8\%). Its single-trial gains exceed those of every baseline in both experiments (\Cref{sec:aug-single}).

For the CLIP-target decoders, extra repetitions of recorded images help more than new images for at least 50 of 60 subject-generator pairs (\Cref{sec:aug-details}). DeCaF's single-trial gain with ImageNet images nevertheless shows that it produces learnable, image-specific responses for concepts outside THINGS.

DeCaF augmentation with THINGS images also improves every image-reconstruction metric, raising CLIP identification from 70.7\% to 73.6\% (\Cref{sec:reconstruction}, examples in \Cref{fig:recon-full}).

% =========================================================================
\section{Conclusion}
\label{sec:conclusion}
% =========================================================================

We set out to test whether synthetic EEG retains the information about the image that evoked it, and found that close agreement with recorded signal statistics does not guarantee it. Measured through EEG-to-image decoding, several recent generators carry little image-specific information, and decoders trained on their outputs fail on real EEG. DeCaF addresses this gap by using a frozen EEG decoder as a training signal on the one-step estimates of a flow-matching model. It retains the most stimulus information of all tested generators, matches the spectra of recorded single trials most closely, and its synthetic trials improve EEG-to-image decoding of real brain activity more than twice as much as those of any other generator. Calibrating a generator against a frozen decoder of its target domain is not specific to EEG, and we expect it to carry over to other neural recording modalities with pretrained decoders.

Extending the evaluation beyond THINGS-EEG2 to further datasets, subjects, recording setups, modalities and tasks is a natural next step to establish how broadly these findings hold. DeCaF brings in-silico neuroscience closer to predicting brain responses to images that were never recorded, and it offers brain-computer interfaces a way to address the scarcity of recordings. By making stimulus information a measurable dimension of fidelity, this work moves generative models of neural signals from resembling brain activity towards capturing what it encodes.

\bibliographystyle{ieeenat_fullname}
\bibliography{main}

@article{AlecRadford2021LearningTransferableVisual,
  title = {Learning {{Transferable Visual Models From Natural Language Supervision}}},
  author = {{Alec Radford} and {Jong Wook Kim} and {Chris Hallacy} and {Aditya Ramesh} and {Gabriel Goh} and {Sandhini Agarwal} and {Girish Sastry} and {Amanda Askell} and {Pamela Mishkin} and {Jack Clark} and {Gretchen Krueger} and {Ilya Sutskever}},
  doi = {10.48550/arxiv.2103.00020},
  year = {2021},
  journal = {arXiv preprint arXiv:2103.00020}
}

@article{Beliy2024WisdomCrowdBrains,
  title = {The {{Wisdom}} of a {{Crowd}} of {{Brains}}: {{A Universal Brain Encoder}}},
  author = {Beliy, Roman and Wasserman, Navve and Zalcher, Amit and Irani, Michal},
  doi = {10.48550/arxiv.2406.12179},
  year = {2024},
  journal = {arXiv preprint arXiv:2406.12179}
}

@article{Benchetrit2026BoostingBraintoImageDecoding,
  title = {Boosting {{Brain}}-to-{{Image Decoding}} with {{TRIBE}} v2 {{Data Augmentation}}},
  author = {Benchetrit, Yohann and Careil, Marlène and Dahan, Simon and Banville, Hubert and {d'Ascoli}, Stéphane and King, Jean-Rémi},
  doi = {10.48550/arXiv.2606.06345},
  year = {2026},
  journal = {arXiv preprint arXiv:2606.06345}
}

@article{Berrada2025BoostingLatentDiffusion,
  title = {Boosting {{Latent Diffusion}} with {{Perceptual Objectives}}},
  author = {Berrada, Tariq and Astolfi, Pietro and Hall, Melissa and Havasi, Marton and Benchetrit, Yohann and Romero-Soriano, Adriana and Alahari, Karteek and Drozdzal, Michal and Verbeek, Jakob},
  doi = {10.48550/arXiv.2411.04873},
  year = {2025},
  journal = {arXiv preprint arXiv:2411.04873}
}

@article{Bethge2022EEG2VecLearningAffective,
  title = {{{EEG2Vec}}: {{Learning Affective EEG Representations}} via {{Variational Autoencoders}}},
  author = {Bethge, David and Schmidt, Albrecht and Hallgarten, Philipp and Grosse-Puppendahl, Tobias and Kari, Mohamed and Chuang, Lewis L. and Özdenizci, Ozan},
  doi = {10.48550/arXiv.2207.08002},
  year = {2022},
  journal = {arXiv preprint arXiv:2207.08002}
}

@article{Chen2020ShapePerceptionHighchannelcounta,
  title = {Shape Perception via a High-Channel-Count Neuroprosthesis in Monkey Visual Cortex},
  author = {Chen, Xing and Wang, Feng and Fernandez, Eduardo and Roelfsema, Pieter R.},
  volume = {370},
  number = {6521},
  pages = {1191--1196},
  publisher = {American Association for the Advancement of Science},
  doi = {10.1126/science.abd7435},
  year = {2020},
  journal = {Science}
}

@article{Clark2024DirectlyFineTuningDiffusion,
  title = {Directly {{Fine-Tuning Diffusion Models}} on {{Differentiable Rewards}}},
  author = {Clark, Kevin and Vicol, Paul and Swersky, Kevin and Fleet, David J.},
  doi = {10.48550/arXiv.2309.17400},
  year = {2024},
  journal = {arXiv preprint arXiv:2309.17400}
}

@article{Cohen2017WhereDoesEEG,
  title = {Where {{Does EEG Come From}} and {{What Does It Mean}}?},
  author = {Cohen, Michael X.},
  doi = {10.1016/j.tins.2017.02.004},
  year = {2017},
  journal = {Trends in Neurosciences}
}

@inproceedings{Deng2009ImageNetLargescaleHierarchical,
  title = {{{ImageNet}}: {{A}} Large-Scale Hierarchical Image Database},
  author = {Deng, Jia and Dong, Wei and Socher, Richard and Li, Li-Jia and Li, Kai and Fei-Fei, Li},
  booktitle = {2009 {{IEEE Conference}} on {{Computer Vision}} and {{Pattern Recognition}}},
  pages = {248--255},
  year = {2009}
}

@article{Doerig2023NeuroconnectionistResearchProgramme,
  title = {The Neuroconnectionist Research Programme},
  author = {Doerig, Adrien and Sommers, Rowan P. and Seeliger, Katja and Richards, Blake and Ismael, Jenann and Lindsay, Grace W. and Kording, Konrad P. and Konkle, Talia and {van Gerven}, Marcel A. J. and Kriegeskorte, Nikolaus and Kietzmann, Tim C.},
  volume = {24},
  number = {7},
  pages = {431--450},
  publisher = {Nature Publishing Group},
  doi = {10.1038/s41583-023-00705-w},
  year = {2023},
  journal = {Nature Reviews Neuroscience}
}

@article{Doner2025LUNAEfficientTopologyAgnostic,
  title = {{{LUNA}}: {{Efficient}} and {{Topology-Agnostic Foundation Model}} for {{EEG Signal Analysis}}},
  author = {Döner, Berkay and Ingolfsson, Thorir Mar and Benini, Luca and Li, Yawei},
  doi = {10.48550/arXiv.2510.22257},
  year = {2025},
  journal = {arXiv preprint arXiv:2510.22257}
}

@article{Esteban2017RealvaluedMedicalTime,
  title = {Real-Valued ({{Medical}}) {{Time Series Generation}} with {{Recurrent Conditional GANs}}},
  author = {Esteban, Cristóbal and Hyland, Stephanie L. and Rätsch, Gunnar},
  doi = {10.48550/arXiv.1706.02633},
  year = {2017},
  journal = {arXiv preprint arXiv:1706.02633}
}

@article{Fernandez2021VisualPerceptsEvoked,
  title = {Visual Percepts Evoked with an Intracortical 96-Channel Microelectrode Array Inserted in Human Occipital Cortex},
  author = {Fern{\'a}ndez, Eduardo and Alfaro, Arantxa and Soto-S{\'a}nchez, Cristina and others},
  journal = {The Journal of Clinical Investigation},
  volume = {131},
  number = {23},
  pages = {e151331},
  year = {2021},
  doi = {10.1172/JCI151331}
}

@article{Gifford2022LargeRichEEG,
  title = {A Large and Rich {{EEG}} Dataset for Modeling Human Visual Object Recognition},
  author = {Gifford, Alessandro T. and Dwivedi, Kshitij and Roig, Gemma and Cichy, Radoslaw M.},
  doi = {10.1016/j.neuroimage.2022.119754},
  year = {2022},
  journal = {NeuroImage}
}

@article{Gifford2025SilicoDiscoveryRepresentationala,
  title = {In Silico Discovery of Representational Relationships across Visual Cortex},
  author = {Gifford, Alessandro T. and Jastrz{\k{e}}bowska, Maya A. and Singer, Johannes J. D. and Cichy, Radoslaw M.},
  volume = {9},
  number = {10},
  pages = {2079--2098},
  publisher = {Nature Publishing Group},
  doi = {10.1038/s41562-025-02252-z},
  year = {2025},
  journal = {Nature Human Behaviour}
}

@inproceedings{Gifford2026ResourceEncodingModels,
  title = {A Resource of Encoding Models for in Silico Neuroscience},
  author = {Gifford, Alessandro Thomas and Bersch, Domenic and Janini, Daniel and Roig, Gemma and Cichy, Radoslaw Martin},
  year = {2026},
  booktitle = {9th {{Annual Conference}} on {{Cognitive Computational Neuroscience}}}
}

@article{Gramfort2013MEGEEGData,
  title = {{{MEG}} and {{EEG}} Data Analysis with {{MNE-Python}}},
  author = {Gramfort, Alexandre and Luessi, Martin and Larson, Eric and Engemann, Denis A. and Strohmeier, Daniel and Brodbeck, Christian and Goj, Roman and Jas, Mainak and Brooks, Teon and Parkkonen, Lauri and Hämäläinen, Matti},
  volume = {7},
  pages = {267},
  doi = {10.3389/fnins.2013.00267},
  year = {2013},
  journal = {Frontiers in Neuroscience}
}

@article{Heusel2018GANsTrainedTwo,
  title = {{{GANs Trained}} by a {{Two Time-Scale Update Rule Converge}} to a {{Local Nash Equilibrium}}},
  author = {Heusel, Martin and Ramsauer, Hubert and Unterthiner, Thomas and Nessler, Bernhard and Hochreiter, Sepp},
  doi = {10.48550/arXiv.1706.08500},
  year = {2018},
  journal = {arXiv preprint arXiv:1706.08500}
}

@article{Jia2024AssessingPotentialData,
  title = {Assessing the Potential of Data Augmentation in {EEG} Functional Connectivity for Early Detection of Alzheimer's Disease},
  author = {Jia, Hao and Huang, Zihao and Caiafa, Cesar F. and Duan, Feng and Zhang, Yu and Sun, Zhe and Sol{\'e}-Casals, Jordi},
  journal = {Cognitive Computation},
  volume = {16},
  number = {1},
  pages = {229--242},
  year = {2024},
  doi = {10.1007/s12559-023-10188-7}
}

@inproceedings{Jiang2024LargeBrainModel,
  title = {Large {{Brain Model}} for {{Learning Generic Representations}} with {{Tremendous EEG Data}} in {{BCI}}},
  booktitle = {{{ICLR}}},
  author = {Jiang, Wei-Bang and Zhao, Li-Ming and Lu, Bao-Liang},
  doi = {10.48550/arXiv.2405.18765},
  year = {2024}
}

@misc{King2026NeuralSetHighPerformingPython,
  title = {{{NeuralSet}}: {{A High-Performing Python Package}} for {{Neuro-AI}}},
  author = {King, Jean-Rémi and Bel, Corentin and Evanson, Linnea and Gadonneix, Julien and Houhamdi, Sophia and Raugel, Josephine and Revilla, Andrea Santos and Bonnaire, Julie and Caucheteux, Charlotte and Défossez, Alexandre and Desbordes, Théo and Diego-Simón, Pablo and Khanna, Shubh and Millet, Juliette and Orhan, Pierre and Panchavati, Saarang and Ratouchniak, Antoine and Thual, Alexis and Begany, Katelyn and Benchetrit, Yohann and Careil, Marlène and Banville, Hubert},
  year = {2026},
  howpublished = {\url{https://kingjr.github.io/files/neuralset.pdf}}
}

@article{Li2024ControlNetImprovingConditional,
  title = {{{ControlNet}}++: {{Improving Conditional Controls}} with {{Efficient Consistency Feedback}}},
  author = {Li, Ming and Yang, Taojiannan and Kuang, Huafeng and Wu, Jie and Wang, Zhaoning and Xiao, Xuefeng and Chen, Chen},
  doi = {10.48550/arXiv.2404.07987},
  year = {2024},
  journal = {arXiv preprint arXiv:2404.07987}
}

@article{Li2024VisualDecodingReconstruction,
  title = {Visual {{Decoding}} and {{Reconstruction}} via {{EEG Embeddings}} with {{Guided Diffusion}}},
  author = {Li, Dongyang and Wei, Chen and Li, Shiying and Zou, Jiachen and Qin, Haoyang and Liu, Quanying},
  doi = {10.48550/arxiv.2403.07721},
  year = {2024},
  journal = {arXiv preprint arXiv:2403.07721}
}

@article{Li2026BackBasicsLet,
  title = {Back to {{Basics}}: {{Let Denoising Generative Models Denoise}}},
  author = {Li, Tianhong and He, Kaiming},
  doi = {10.48550/arXiv.2511.13720},
  year = {2026},
  journal = {arXiv preprint arXiv:2511.13720}
}

@article{Li2026EveryBrainGenerateEEG,
  title = {{{EveryBrain}}: {{Generate EEG Responses From Images}} for {{Specified Individuals}}},
  author = {Li, Boang and Cao, Hui and Chen, Badong and Wang, Tao and Zhang, Jie},
  volume = {36},
  number = {2},
  pages = {1893--1906},
  doi = {10.1109/TCSVT.2025.3607971},
  year = {2026},
  journal = {IEEE Transactions on Circuits and Systems for Video Technology}
}

@article{Lipman2023FlowMatchingGenerative,
  title = {Flow {{Matching}} for {{Generative Modeling}}},
  author = {Lipman, Yaron and Chen, Ricky T. Q. and Ben-Hamu, Heli and Nickel, Maximilian and Le, Matt},
  doi = {10.48550/arXiv.2210.02747},
  year = {2023},
  journal = {arXiv preprint arXiv:2210.02747}
}

@article{Liu2022FlowStraightFast,
  title = {Flow {{Straight}} and {{Fast}}: {{Learning}} to {{Generate}} and {{Transfer Data}} with {{Rectified Flow}}},
  author = {Liu, Xingchao and Gong, Chengyue and Liu, Qiang},
  doi = {10.48550/arXiv.2209.03003},
  year = {2022},
  journal = {arXiv preprint arXiv:2209.03003}
}

@article{Liu2026NotAllEEGMoments,
  title = {Not All {EEG} Moments Are Equal: Position-Adaptive Time Scheduling for {EEG} Generation},
  author = {Liu, Boheng and Li, Ziyu and Duan, Chenghua and Li, Qing and Wu, Xia},
  doi = {10.48550/arXiv.2608.00048},
  note = {Version 1},
  year = {2026},
  journal = {arXiv preprint arXiv:2608.00048}
}

@article{Ma2026PixelGenImprovingPixel,
  title = {{{PixelGen}}: {{Improving Pixel Diffusion}} with {{Perceptual Supervision}}},
  author = {Ma, Zehong and Xu, Ruihan and Zhang, Shiliang},
  doi = {10.48550/arXiv.2602.02493},
  year = {2026},
  journal = {arXiv preprint arXiv:2602.02493}
}

@article{Mai2026NeuroFlowUnifiedVisual,
  title = {{{NeuroFlow}}: {{Toward Unified Visual Encoding}} and {{Decoding}} from {{Neural Activity}}},
  author = {Mai, Weijian and Nan, Mu and Zhu, Yu and Cao, Jiahang and Zhang, Rui and Dai, Yuqin and Song, Chunfeng and Luo, Andrew F. and Wu, Jiamin},
  doi = {10.48550/arXiv.2604.09817},
  year = {2026},
  journal = {arXiv preprint arXiv:2604.09817}
}

@article{Martins2023DataAugmentationEffects,
  title = {Data Augmentation Effects on Highly Imbalanced {EEG} Datasets for Automatic Detection of Photoparoxysmal Responses},
  author = {Martins, Fernando Moncada and Gonz{\'a}lez Su{\'a}rez, V{\'i}ctor Manuel and Villar Flecha, Jos{\'e} Ram{\'o}n and Garc{\'i}a L{\'o}pez, Beatriz},
  journal = {Sensors},
  volume = {23},
  number = {4},
  pages = {2312},
  year = {2023},
  doi = {10.3390/s23042312}
}

@article{Mathis2024DecodingBrainNeural,
  title = {Decoding the Brain: {{From}} Neural Representations to Mechanistic Models},
  author = {Mathis, Mackenzie Weygandt and Rotondo, Adriana Perez and Chang, Edward F. and Tolias, Andreas S. and Mathis, Alexander},
  doi = {10.1016/j.cell.2024.08.051},
  year = {2024},
  journal = {Cell}
}

@article{Miller1995WordNetLexicalDatabase,
  title = {{{WordNet}}: A Lexical Database for {{English}}},
  author = {Miller, George A.},
  journal = {Communications of the ACM},
  volume = {38},
  number = {11},
  pages = {39--41},
  year = {1995},
  doi = {10.1145/219717.219748}
}

@article{Oquab2024DINOv2LearningRobust,
  title = {{{DINOv2}}: {{Learning Robust Visual Features}} without {{Supervision}}},
  author = {Oquab, Maxime and Darcet, Timothée and Moutakanni, Théo and Vo, Huy and Szafraniec, Marc and Khalidov, Vasil and Fernandez, Pierre and Haziza, Daniel and Massa, Francisco and El-Nouby, Alaaeldin and Assran, Mahmoud and Ballas, Nicolas and Galuba, Wojciech and Howes, Russell and Huang, Po-Yao and Li, Shang-Wen and Misra, Ishan and Rabbat, Michael and Sharma, Vasu and Synnaeve, Gabriel and Xu, Hu and Jegou, Hervé and Mairal, Julien and Labatut, Patrick and Joulin, Armand and Bojanowski, Piotr},
  doi = {10.48550/arxiv.2304.07193},
  year = {2024},
  journal = {arXiv preprint arXiv:2304.07193}
}

@article{Ouahidi2025REVEFoundationModel,
  title = {{{REVE}}: {{A Foundation Model}} for {{EEG}} -- {{Adapting}} to {{Any Setup}} with {{Large-Scale Pretraining}} on 25,000 {{Subjects}}},
  author = {Ouahidi, Yassine El and Lys, Jonathan and Thölke, Philipp and Farrugia, Nicolas and Pasdeloup, Bastien and Gripon, Vincent and Jerbi, Karim and Lioi, Giulia},
  doi = {10.48550/arXiv.2510.21585},
  year = {2025},
  journal = {arXiv preprint arXiv:2510.21585}
}

@article{Ozcelik2023NaturalSceneReconstruction,
  title = {Natural Scene Reconstruction from {{fMRI}} Signals Using Generative Latent Diffusion},
  author = {Ozcelik, Furkan and VanRullen, Rufin},
  doi = {10.48550/arxiv.2303.05334},
  year = {2023},
  journal = {arXiv preprint arXiv:2303.05334}
}

@inproceedings{Peebles2023ScalableDiffusionModels,
  title = {Scalable {{Diffusion Models}} with {{Transformers}}},
  booktitle = {Proceedings of the {{IEEE}}/{{CVF}} International Conference on Computer Vision},
  author = {Peebles, William and Xie, Saining},
  publisher = {arXiv},
  doi = {10.48550/ARXIV.2212.09748},
  year = {2023}
}

@inproceedings{Ridnik2021ImageNet21KPretrainingMasses,
  title = {{{ImageNet-21K}} Pretraining for the Masses},
  author = {Ridnik, Tal and Ben-Baruch, Emanuel and Noy, Asaf and Zelnik-Manor, Lihi},
  booktitle = {Proceedings of the {{Neural Information Processing Systems Track}} on {{Datasets}} and {{Benchmarks}}},
  year = {2021}
}

@article{Santos-Mayo2026Concept2BrainAIModel,
  title = {{{Concept2Brain}}: An {{AI}} Model for Predicting Neurophysiological Responses to Text and Pictures},
  author = {Santos-Mayo, Alejandro and Gilbert, Faith and Mirifar, Arash and Tebbe, Anna-Lena and Fang, Ruogu and Ding, Mingzhou and Keil, Andreas},
  volume = {17},
  number = {1},
  pages = {8961},
  publisher = {Nature Publishing Group},
  doi = {10.1038/s41467-026-75653-x},
  year = {2026},
  journal = {Nature Communications}
}

@article{Sauer2023AdversarialDiffusionDistillation,
  title = {Adversarial {{Diffusion Distillation}}},
  author = {Sauer, Axel and Lorenz, Dominik and Blattmann, Andreas and Rombach, Robin},
  doi = {10.48550/arXiv.2311.17042},
  year = {2023},
  journal = {arXiv preprint arXiv:2311.17042}
}

@article{Scotti2023ReconstructingMindsEye,
  title = {Reconstructing the {{Mind}}'s {{Eye}}: {{fMRI}}-to-{{Image}} with {{Contrastive Learning}} and {{Diffusion Priors}}},
  author = {Scotti, Paul S. and Banerjee, Atmadeep and Goode, Jimmie and Shabalin, Stepan and Nguyen, Alex and Cohen, Ethan and Dempster, Aidan J. and Verlinde, Nathalie and Yundler, Elad and Weisberg, David and Norman, Kenneth A. and Abraham, Tanishq Mathew},
  doi = {10.48550/arXiv.2305.18274},
  year = {2023},
  journal = {arXiv preprint arXiv:2305.18274}
}

@article{Song2024DecodingNaturalImages,
  title = {Decoding {{Natural Images}} from {{EEG}} for {{Object Recognition}}},
  author = {Song, Yonghao and Liu, Bingchuan and Li, Xiang and Shi, Nanlin and Wang, Yijun and Gao, Xiaorong},
  publisher = {arXiv},
  doi = {10.48550/arXiv.2308.13234},
  year = {2024},
  journal = {International Conference on Learning Representations}
}

@article{Wang2026LetEEGModels,
  title = {Let {{EEG Models Learn EEG}}},
  author = {Wang, Yifan and Ma, Yijia and Li, Wen and You, Chenyu},
  doi = {10.48550/arXiv.2605.21280},
  year = {2026},
  journal = {arXiv preprint arXiv:2605.21280}
}

@inproceedings{Wu2025BridgingVisionBrainGap,
  title = {Bridging the {{Vision-Brain Gap}} with an {{Uncertainty-Aware Blur Prior}}},
  booktitle = {Proceedings of the {{Computer Vision}} and {{Pattern Recognition Conference}}},
  author = {Wu, Haitao and Li, Qing and Zhang, Changqing and He, Zhen and Ying, Xiaomin},
  doi = {10.48550/arXiv.2503.04207},
  year = {2025}
}

@article{Xu2023ImageRewardLearningEvaluating,
  title = {{{ImageReward}}: {{Learning}} and {{Evaluating Human Preferences}} for {{Text}}-to-{{Image Generation}}},
  author = {Xu, Jiazheng and Liu, Xiao and Wu, Yuchen and Tong, Yuxuan and Li, Qinkai and Ding, Ming and Tang, Jie and Dong, Yuxiao},
  doi = {10.48550/arXiv.2304.05977},
  year = {2023},
  journal = {arXiv preprint arXiv:2304.05977}
}

@article{Xu2026ImagetoBrainSignalGeneration,
  title = {Image-to-{{Brain Signal Generation}} for {{Visual Prosthesis}} with {{CLIP Guided Multimodal Diffusion Models}}},
  author = {Xu, Ganxi and Lai, Zhao-Rong and Tang, Yuting and Song, Yonghao and Zhou, Guoxu and {wang}, Boyu and Zhu, Jian and Long, Jinyi},
  doi = {10.48550/arXiv.2509.00787},
  year = {2026},
  journal = {arXiv preprint arXiv:2509.00787}
}

@article{Xu2026ViBEVisualtoMEEG,
  title = {{{ViBE}}: {{Visual}}-to-{{M}}/{{EEG Brain Encoding}} via {{Spatio-Temporal VAE}} and {{Distribution-Aligned Projection}}},
  author = {Xu, Ganxi and Lai, Zhao-Rong and Tang, Yuting and Song, Yonghao and Zhou, Shuyan and Zhou, Guoxu and Wang, Boyu and Zhu, Jian and Long, Jinyi},
  doi = {10.48550/arXiv.2604.26218},
  year = {2026},
  journal = {arXiv preprint arXiv:2604.26218}
}

@inproceedings{Yao2025ReconstructionVsGeneration,
  title = {Reconstruction vs. {{Generation}}: {{Taming Optimization Dilemma}} in {{Latent Diffusion Models}}},
  booktitle = {Proceedings of the {{Computer Vision}} and {{Pattern Recognition Conference}}},
  author = {Yao, Jingfeng and Yang, Bin and Wang, Xinggang},
  doi = {10.48550/arXiv.2501.01423},
  year = {2025}
}

@article{Ye2023IPAdapterTextCompatible,
  title = {{{IP-Adapter}}: {{Text Compatible Image Prompt Adapter}} for {{Text}}-to-{{Image Diffusion Models}}},
  author = {Ye, Hu and Zhang, Jun and Liu, Sibo and Han, Xiao and Yang, Wei},
  doi = {10.48550/arXiv.2308.06721},
  year = {2023},
  journal = {arXiv preprint arXiv:2308.06721}
}

@article{Yu2025MetaLearningInContextTransformer,
  title = {Meta-{{Learning}} an {{In-Context Transformer Model}} of {{Human Higher Visual Cortex}}},
  author = {Yu, Muquan and Nan, Mu and Adeli, Hossein and Prince, Jacob S. and Pyles, John A. and Wehbe, Leila and Henderson, Margaret M. and Tarr, Michael J. and Luo, Andrew F.},
  doi = {10.48550/arXiv.2505.15813},
  year = {2025},
  journal = {arXiv preprint arXiv:2505.15813}
}

@article{Yu2025RepresentationAlignmentGeneration,
  title = {Representation {{Alignment}} for {{Generation}}: {{Training Diffusion Transformers Is Easier Than You Think}}},
  author = {Yu, Sihyun and Kwak, Sangkyung and Jang, Huiwon and Jeong, Jongheon and Huang, Jonathan and Shin, Jinwoo and Xie, Saining},
  doi = {10.48550/arXiv.2410.06940},
  year = {2025},
  journal = {arXiv preprint arXiv:2410.06940}
}

@article{Zhang2025NeuroBridgeBioInspiredSelfSupervised,
  title = {{{NeuroBridge}}: {{Bio-Inspired Self-Supervised EEG}}-to-{{Image Decoding}} via {{Cognitive Priors}} and {{Bidirectional Semantic Alignment}}},
  author = {Zhang, Wenjiang and Wang, Sifeng and Su, Yuwei and Li, Xinyu and Zhang, Chen and Zhong, Suyu},
  doi = {10.48550/arXiv.2511.06836},
  year = {2025},
  journal = {arXiv preprint arXiv:2511.06836}
}

@article{Zheng2025DiffusionTransformersRepresentation,
  title = {Diffusion {{Transformers}} with {{Representation Autoencoders}}},
  author = {Zheng, Boyang and Ma, Nanye and Tong, Shengbang and Xie, Saining},
  doi = {10.48550/arXiv.2510.11690},
  year = {2025},
  journal = {arXiv preprint arXiv:2510.11690}
}

@article{dAscoli2025TRIBETRImodalBrain,
  title = {{{TRIBE}}: {{TRImodal Brain Encoder}} for Whole-Brain {{fMRI}} Response Prediction},
  author = {{d'Ascoli}, Stéphane and Rapin, Jérémy and Benchetrit, Yohann and Banville, Hubert and King, Jean-Rémi},
  year = {2025},
  journal = {arXiv preprint arXiv:2507.22229}
}

@article{dAscoli2026FoundationModelVision,
  title = {A Foundation Model of Vision, Audition, and Language for in-Silico Neuroscience},
  author = {{d'Ascoli}, Stéphane and Rapin, Jérémy and Benchetrit, Yohann and Brookes, Teon and Begany, Katelyn and Raugel, Joséphine and Banville, Hubert and King, Jean-Rémi},
  year = {2026},
  journal = {arXiv preprint arXiv:2605.04326}
}
\clearpage
\appendix
\section{Appendix}
\label{sec:appendix}

\subsection{LLM usage statement}

We used OpenAI ChatGPT, Anthropic Claude, and Google Gemini to review the manuscript for clarity, provide feedback on the work, assist with research code and figure preparation, and gain an overview of the related literature.

\subsection{DeCaF training}
\label{sec:training}

DeCaF XL (115M parameters, width 1024, 8 layers, 8 heads, 315 tokens) is trained jointly on all single training trials of the ten subjects, 668,400 trials of the 16,540 training images. We use AdamW ($\beta = (0.9, 0.999)$, weight decay 0.05) with a constant learning rate of $10^{-4}$, batch size 128, gradient clipping at norm 1.0 and bf16 mixed precision for 150,000 steps (about 29 epochs), which takes about 16 h on one NVIDIA RTX PRO 6000 Blackwell GPU. The flow time $t$ is drawn uniformly per sample. For classifier-free guidance, the image condition and the subject are each replaced by a learned null embedding with probability 0.1. The frozen REVE calibrator receives the one-step estimate and the recorded trial without further transformation, and $\mathcal{L}_\text{dec}$ averages the squared difference of their mean-pooled features. We evaluate the final checkpoint at step 150,000. TSTR and the augmentation experiments sample this model only for the training images of one half.

\subsection{Model ablation}
\label{sec:ablations}

We vary the guidance weight of DeCaF XL at sampling time (\Cref{tab:ablations}). Each variant is scored over subjects with the same per-subject LaBraM decoders as the main results.

\textbf{Guidance.} The guidance weight trades signal fidelity against stimulus information. Without guidance ($w_g = 1$), $r$ is close to its highest value but TRTS at $k = 1$ drops by more than half. Stronger guidance raises TRTS up to $w_g = 10$ and lowers it slightly beyond, whereas $r$ and TS-FID degrade monotonically. We use $w_g = 3.5$, which keeps TS-FID close to its unguided value while recovering most of the stimulus information.

\begin{table*}[t]
    \caption{\textbf{Guidance ablation} on the validation set with metrics as in \Cref{tab:main}. $w_g = 3.5$ was selected for our DeCaF model as a trade-off between average signal fidelity and stimulus retention. Each setting generates one trial per real trial. Best value in bold, second underlined.}
    \label{tab:ablations}
    \centering
    \footnotesize
    \begin{tabular*}{\textwidth}{@{\extracolsep{\fill}}lcccc@{}}
        \toprule
        Guidance & $r$ $\uparrow$ & TS-FID $\downarrow$ & TRTS $k = 1$ $\uparrow$ & TRTS $k = 80$ $\uparrow$ \\
        \midrule
        $w_g = 1$ (w/o) & \textbf{0.462} $\pm$ 0.095 & \textbf{2.48} $\pm$ 1.5 & 26.9 $\pm$ 4.8 & 62.5 $\pm$ 8.6 \\
        $w_g = 3.5$ & 0.429 $\pm$ 0.083 & \underline{2.50} $\pm$ 1.3 & 62.7 $\pm$ 7.6 & \underline{80.2} $\pm$ 9.0 \\
        $w_g = 5$ & 0.392 $\pm$ 0.077 & 2.68 $\pm$ 1.2 & 68.0 $\pm$ 7.6 & 80.0 $\pm$ 8.3 \\
        $w_g = 10$ & 0.301 $\pm$ 0.067 & 4.21 $\pm$ 1.0 & \textbf{71.7} $\pm$ 7.7 & \textbf{80.4} $\pm$ 7.5 \\
        $w_g = 15$ & 0.250 $\pm$ 0.062 & 6.99 $\pm$ 1.0 & \underline{71.1} $\pm$ 8.0 & \underline{80.2} $\pm$ 6.7 \\
        \bottomrule
    \end{tabular*}
\end{table*}

\textbf{Decoder-loss onset.} The weighting $w(t)$ applies $\mathcal{L}_\text{dec}$ only for $t \geq t_\text{min}$ (\Cref{tab:tmin}). A later onset raises $r$ slightly. TRTS at $k = 80$ stays between 78\% and 81\% from $t_\text{min} = 0$ to 0.6, with differences well below the spread across subjects, and drops to 64.6\% at 0.8. We use $t_\text{min} = 0.2$, which gives the lowest TS-FID (2.21 against 2.37 to 2.60 for the other onsets).

\begin{table}[t]
    \caption{\textbf{Decoder-loss onset} $t_\text{min}$ on the validation set, mean over subjects. DeCaF uses $t_\text{min} = 0.2$. Best value in bold, second underlined.}
    \label{tab:tmin}
    \centering
    \footnotesize
    \begin{tabular*}{\linewidth}{@{\extracolsep{\fill}}lcccc@{}}
        \toprule
        \multirow{2}{*}{$t_\text{min}$} & \multirow{2}{*}{$r$ $\uparrow$} & \multirow{2}{*}{TS-FID $\downarrow$} & \multicolumn{2}{c}{TRTS top-5 (\%) $\uparrow$} \\
        \cmidrule(l){4-5}
        & & & $k = 1$ & $k = 80$ \\
        \midrule
        0.0 & 0.427 & \underline{2.37} & \textbf{62.7} & \textbf{81.3} \\
        0.2 & 0.420 & \textbf{2.21} & \underline{62.6} & 79.8 \\
        0.4 & 0.439 & 2.45 & 61.8 & \underline{80.6} \\
        0.6 & \underline{0.446} & 2.60 & 59.3 & 77.9 \\
        0.8 & \textbf{0.464} & 2.52 & 47.7 & 64.6 \\
        \bottomrule
    \end{tabular*}
\end{table}

\textbf{Calibrator.} The REVE decoder behind $\mathcal{L}_\text{dec}$ is trained on the pooled training trials of all subjects and retrieves DINOv2 features. On the real test half it reaches 54.0\% top-5 for single trials and 90.8\% after averaging 80 repetitions, above the per-subject LaBraM decoders with the same target (44.1\% and 84.4\%, $p \leq 0.031$, Wilcoxon over subjects). It is thus a stronger decoder of real EEG than the evaluation decoders, which differ from it in architecture and image space.

\textbf{Model capacity.} We scale the DeCaF transformer from the S model to the XXL model (\Cref{tab:scaling}). XL is the final model used in the main results. M, L, XL and XXL are trained from scratch on all subjects with the same data, objective and optimization settings as S. Only width and depth change. All five models are scored with the same per-subject LaBraM decoders.

Retrieval grows steadily with capacity from 2.5M to 222M parameters and exceeds the real-data reference at $k = 80$ from size M on (\Cref{tab:scaling}). Signal fidelity saturates earlier, as TS-FID changes little beyond M, where waveform correlation also peaks. Larger models therefore mainly add stimulus information rather than matching signal statistics more closely. The step from XL to XXL doubles the parameters for only 1.4 points of single-trial TRTS and slightly lowers waveform correlation, so we use XL for all main results.

\begin{table*}[t]
    \caption{\textbf{Model capacity} on the validation set, with metrics as in \Cref{tab:main}. The XL model was chosen for the final DeCaF experiments as a trade-off between average signal fidelity, stimulus retention and computational cost.}
    \label{tab:scaling}
    \centering
    \footnotesize
    \begin{tabular*}{\textwidth}{@{\extracolsep{\fill}}lccccc@{}}
        \toprule
        Metric & S & M & L & XL & XXL \\
        \midrule
        dim / layers & 256 / 2 & 512 / 4 & 768 / 6 & 1024 / 8 & 1280 / 10 \\
        Parameters & 2.50M & 15.8M & 50.0M & 115M & 222M \\
        \midrule[0.3pt]
        $r$ $\uparrow$ & 0.423 $\pm$ 0.12 & \textbf{0.455} $\pm$ 0.096 & 0.452 $\pm$ 0.083 & 0.429 $\pm$ 0.083 & 0.411 $\pm$ 0.083 \\
        TS-FID $\downarrow$ & 3.93 $\pm$ 2.6 & 2.43 $\pm$ 1.3 & 2.40 $\pm$ 1.6 & 2.50 $\pm$ 1.3 & \textbf{2.27} $\pm$ 0.89 \\
        \midrule[0.3pt]
        TRTS $k = 1$ (\%) $\uparrow$ & 49.4 $\pm$ 6.7 & 56.0 $\pm$ 6.7 & 60.3 $\pm$ 7.0 & 62.7 $\pm$ 7.6 & \textbf{64.1} $\pm$ 7.8 \\
        TRTS $k = 80$ (\%) $\uparrow$ & 66.7 $\pm$ 7.8 & 73.6 $\pm$ 7.1 & 76.0 $\pm$ 8.5 & 80.2 $\pm$ 9.0 & \textbf{81.3} $\pm$ 7.5 \\
        \bottomrule
    \end{tabular*}
\end{table*}

\subsection{Data augmentation}
\label{sec:aug-details}

\begin{figure*}[t]
    \centering
    \begin{subfigure}{0.49\textwidth}
        \centering
        \includegraphics[width=0.95\linewidth]{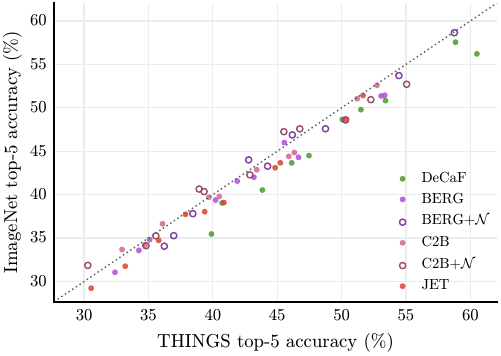}
    \end{subfigure}\hfill
    \begin{subfigure}{0.49\textwidth}
        \centering
        \includegraphics[width=0.95\linewidth]{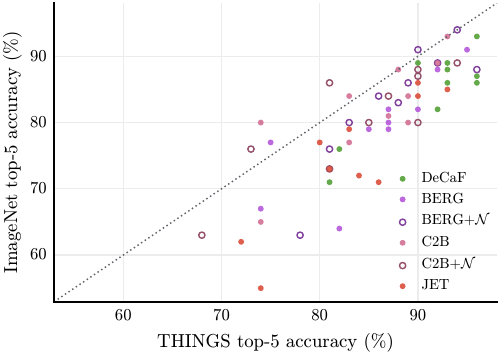}
    \end{subfigure}
    \caption{\textbf{THINGS versus ImageNet augmentation} per subject and generator for the DINOv2-target decoders, for single trials (left) and 80 averaged repetitions (right). Points below the dotted identity line favour extra repetitions of training images over new ImageNet concepts. Extra repetitions help more than new concepts for all generators.}
    \label{fig:augmentation-cmp}
\end{figure*}

Each subject gets its own LaBraM decoder per generator and setting, initialized from the pretrained LaBraM weights and trained with a contrastive loss towards the CLIP-ViT-H image features of the TRTR decoder, which also serves as the real-only reference. Synthetic trials are drawn without replacement and make up one third of the training samples, regardless of the pool size. Training uses AdamW with learning rate $10^{-4}$, weight decay 0.05, a one-cycle cosine schedule with 10\% warm-up, batch size 64 and at most 40 epochs, and stops after five epochs without improvement of the validation top-5 accuracy, as for the TRTR decoder. Architecture, preprocessing, optimizer, sampler and decoder seed are identical across generators and experiments. \Cref{fig:augmentation}, \Cref{fig:augmentation-cmp} and \Cref{fig:augmentation-k1} show both experiments with decoders trained towards DINOv2-giant image features \cite{Oquab2024DINOv2LearningRobust}. Although the DINOv2 decoders show better performance our analysis focuses on the CLIP trained decoders since the decoder used in the loss for DeCaF uses the DINOv2 features to avoid overfitting to the metric.

\textbf{Synthetic data.} DeCaF samples come from the final XL model with guidance $w_g = 3.5$ and 25 Euler steps and BF16 precision. The THINGS experiment uses the generated responses to the 8,270 training images of the TSTR training set half, one synthetic trial per real trial, so these images reach eight repetitions while the other half keeps four real repetitions. The ImageNet experiment conditions each generator on the DINOv2-giant features of 12,630 ImageNet images and draws four trials per image and subject (50,520 trials). BERG and C2B return the same response for every draw, so their ImageNet pools contain only 12,630 distinct trials.

\textbf{Concept-disjoint ImageNet images.} Images are drawn from the ImageNet-21K Winter 2021 release in the processed form of Ridnik et al.~\cite{Ridnik2021ImageNet21KPretrainingMasses}, with 10,450 categories. We map all 1,854 THINGS-EEG2 concepts, the 1,654 training and the 200 test concepts, to WordNet 3.0 synsets \cite{Miller1995WordNetLexicalDatabase}, using 1,801 exact mappings and 53 conservative blocking anchors. An ImageNet category is removed if it is the same synset as, a hyponym of or a hypernym of any THINGS concept or anchor. Categories that share only a more general ancestor are kept. This removes 7,331 categories for overlapping meaning and 290 through anchors, and 334 categories with unresolved name collisions are held out, leaving 2,495 disjoint categories. We restrict these to 1,263 object categories (artifact, natural object or organism, WordNet depth at least 5), sample 10 images per category. The final set has 12,630 images from 1,263 categories.

\textbf{Augmentation comparison.} \Cref{fig:augmentation-cmp} compares the two experiments per subject for the DINOv2-target decoders. Most generator-subject pairs lie below the identity line, 49 of 60 at $k = 1$ and 51 of 60 at $k = 80$, so extra repetitions of the training images are consistently more useful than responses to new concepts under this experiment. The CLIP-target decoders of \Cref{tab:augmentation} agree for 51 of 60 pairs at $k = 1$ and 50 of 60 at $k = 80$.

\subsection{Single-trial augmentation}
\label{sec:aug-single}

\begin{figure}[t]
    \centering
    \includegraphics[width=\linewidth]{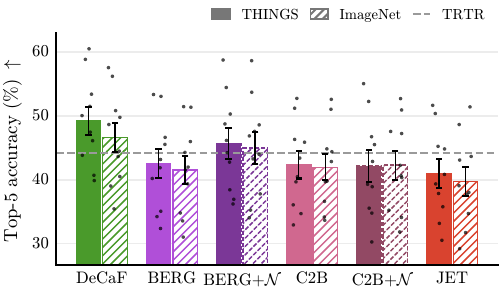}
    \caption{\textbf{Single-trial retrieval with data augmentation} ($k = 1$) for the DINOv2-target decoders, shown as in \Cref{fig:augmentation}. DeCaF improves single-trial retrieval in both experiments. BERG+$\mathcal{N}$ improves it slightly with THINGS images, while the other baselines lower it.}
    \label{fig:augmentation-k1}
\end{figure}

\Cref{tab:augmentation} also lists the single-trial results, and \Cref{fig:augmentation-k1} shows them for the DINOv2-target decoders. DeCaF improves single-trial retrieval in both THINGS and ImageNet experiments and for every subject. After averaging 80 decoder outputs, the THINGS gain grows to 10.8 points, whereas the ImageNet gain falls to 0.8 points. Extra repetitions of training images thus help at both levels, while responses to new ImageNet concepts mainly help single-trial decoding. Among the baselines BERG and BERG+$\mathcal{N}$ improve single-trial retrieval significantly with THINGS images, and only BERG+$\mathcal{N}$ also with ImageNet images, while the other baselines leave it unchanged or lower it.

\subsection{Image reconstruction}
\label{sec:reconstruction}

\begin{figure*}[t]
    \centering
    \includegraphics[width=0.95\textwidth]{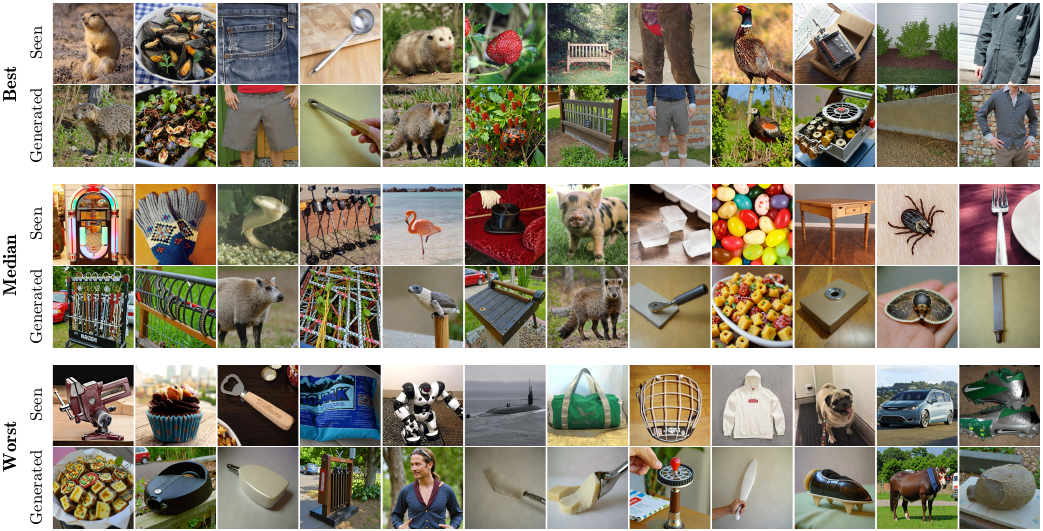}
    \caption{\textbf{Additional reconstructions of the DeCaF augmented decoder}, the 12 best, median and worst reconstructions by CLIP reconstruction metric, each below its seen image. The best recover object and scene, median ones often keep coarse shape or concept.}
    \label{fig:recon-full}
\end{figure*}

To test whether augmentation also improves the visual content a decoder recovers beyond a fixed candidate set, we reconstruct the seen images (\Cref{tab:recon}, examples in \Cref{fig:recon-full}). For every subject and augmentation setting, a LaBraM decoder maps EEG trials to z-scored CLIP embeddings with a mean squared error loss. The 80 predictions per image are averaged and condition SDXL-Turbo \cite{Sauer2023AdversarialDiffusionDistillation} through an IP-Adapter \cite{Ye2023IPAdapterTextCompatible}, with the same noise for every decoder. We score the 100 test images with common low- and high-level metrics \cite{Ozcelik2023NaturalSceneReconstruction,Scotti2023ReconstructingMindsEye,Li2024VisualDecodingReconstruction}.

Extra THINGS repetitions from DeCaF improve every reconstruction metric, most clearly the high-level metrics that capture semantic content, with CLIP identification rising from 70.7\% to 73.6\% (\Cref{tab:recon}). ImageNet augmentation gives smaller and less consistent gains, mirroring the retrieval ranking. All decoders remain far below reconstructions from the true image embedding, which identifies the EEG decoder as the main bottleneck of reconstruction quality.

\begin{table*}[t]
    \caption{\textbf{Image reconstruction} from decoders trained on real data alone or with DeCaF augmentation, mean over subjects. AlexNet, Inception and CLIP give two-way identification (\%, chance 50\%), EffNet-B and SwAV feature distances. The last row reconstructs from the true image embeddings and marks the ceiling of the image generator. *: $p < 0.05$ and **: $p < 0.01$ against real-only training (uncorrected). THINGS augmentation improves every metric.}
    \label{tab:recon}
    \centering
    \small
    \begin{tabular*}{\textwidth}{@{\extracolsep{\fill}}lcccccccc@{}}
        \toprule
        \multirow{2}{*}{Decoder} & \multicolumn{3}{c}{Low-level} & \multicolumn{5}{c}{High-level} \\
        \cmidrule(lr){2-4} \cmidrule(l){5-9}
        & PixCorr $\uparrow$ & SSIM $\uparrow$ & Alex(2) $\uparrow$ & Alex(5) $\uparrow$ & Inception $\uparrow$ & CLIP $\uparrow$ & EffNet-B $\downarrow$ & SwAV $\downarrow$ \\
        \midrule
        Real only & 0.070 & 0.313 & 67.4 & 78.0 & 67.3 & 70.7 & 0.910 & 0.582 \\
        + DeCaF THINGS & \textbf{0.081}* & \textbf{0.318} & \textbf{70.0}* & \textbf{79.6} & \textbf{68.4} & \textbf{73.6}** & \textbf{0.897}** & \textbf{0.567}** \\
        + DeCaF ImageNet & 0.072 & 0.314 & 69.3* & 79.2* & 66.6 & 72.0 & 0.904* & 0.574* \\
        \midrule[0.3pt]
        \gr{True embedding} & \gr{0.239} & \gr{0.344} & \gr{92.8} & \gr{99.4} & \gr{99.7} & \gr{100.0} & \gr{0.417} & \gr{0.277} \\
        \bottomrule
    \end{tabular*}
\end{table*}

\subsection{Band power}
\label{sec:bandpower-details}

\Cref{tab:bandpower} lists the band-power means behind \Cref{fig:bandpower} with their spread across subjects. Band power is the $\log_{10}$ Welch power per Hz of single trial-channel values within the central 99\% of each band, averaged per subject. BERG+$\mathcal{N}$ and C2B+$\mathcal{N}$, whose noise is fitted to the recorded trials, deviate from the real single-trial power by at most 0.15 $\log_{10}$ units, as does DeCaF. Among the other generators, DeCaF lies closest to the real power in four of the five bands, both for single trials and after averaging 80 repetitions, with JET marginally closer in beta and in delta, respectively. Over the full 1--75 Hz spectrum DeCaF deviates from the real power about half as much as JET. Its remaining gap is of the order of the variation between subjects, whereas BERG and C2B lie about 1.8 $\log_{10}$ units below the real single-trial power, far outside this spread.

\begin{table*}[t]
    \caption{\textbf{Band power} over subjects of the $\log_{10}$ Welch power per Hz, for single trials ($k = 1$) and 80 averaged repetitions ($k = 80$). Total power is computed over 1--75 Hz. Closest to the real mean in bold. The noise of BERG+$\mathcal{N}$ and C2B+$\mathcal{N}$ is fitted to the recorded trials. Among the other generators, DeCaF is closest in most bands at both $k$.}
    \label{tab:bandpower}
    \centering
    \footnotesize
    \begin{tabular*}{\textwidth}{@{\extracolsep{\fill}}lcccccc@{}}
        \toprule
        Model & Delta (1--4 Hz) & Theta (4--8 Hz) & Alpha (8--12 Hz) & Beta (12--30 Hz) & Gamma (30--75 Hz) & Total (1--75 Hz) \\
        \midrule
        \multicolumn{7}{@{}l}{\emph{Individual responses}, $k = 1$} \\
        Real & \textminus1.66 $\pm$ 0.15 & \textminus1.75 $\pm$ 0.11 & \textminus1.85 $\pm$ 0.20 & \textminus2.44 $\pm$ 0.11 & \textminus3.28 $\pm$ 0.16 & \textminus2.35 $\pm$ 0.06 \\
        BERG & \textminus3.43 $\pm$ 0.14 & \textminus3.34 $\pm$ 0.15 & \textminus3.63 $\pm$ 0.20 & \textminus4.34 $\pm$ 0.21 & \textminus5.39 $\pm$ 0.13 & \textminus4.11 $\pm$ 0.13 \\
        BERG+$\mathcal{N}$ & \textbf{\textminus1.59} $\pm$ 0.15 & \textminus1.64 $\pm$ 0.14 & \textminus1.71 $\pm$ 0.20 & \textbf{\textminus2.39} $\pm$ 0.12 & \textbf{\textminus3.14} $\pm$ 0.11 & \textbf{\textminus2.27} $\pm$ 0.05 \\
        C2B & \textminus3.59 $\pm$ 0.15 & \textminus3.48 $\pm$ 0.20 & \textminus3.80 $\pm$ 0.21 & \textminus4.57 $\pm$ 0.27 & \textminus5.45 $\pm$ 0.06 & \textminus4.27 $\pm$ 0.15 \\
        C2B+$\mathcal{N}$ & \textbf{\textminus1.59} $\pm$ 0.15 & \textbf{\textminus1.65} $\pm$ 0.14 & \textminus1.71 $\pm$ 0.20 & \textbf{\textminus2.39} $\pm$ 0.12 & \textbf{\textminus3.14} $\pm$ 0.11 & \textbf{\textminus2.27} $\pm$ 0.05 \\
        JET & \textminus1.23 $\pm$ 0.17 & \textminus1.35 $\pm$ 0.09 & \textminus1.52 $\pm$ 0.22 & \textminus2.36 $\pm$ 0.14 & \textminus3.56 $\pm$ 0.14 & \textminus2.07 $\pm$ 0.04 \\
        DeCaF & \textminus1.80 $\pm$ 0.13 & \textminus1.87 $\pm$ 0.08 & \textbf{\textminus1.95} $\pm$ 0.18 & \textminus2.59 $\pm$ 0.09 & \textminus3.43 $\pm$ 0.17 & \textminus2.49 $\pm$ 0.04 \\
        \midrule[0.3pt]
        \multicolumn{7}{@{}l}{\emph{Averaged repetitions}, $k = 80$} \\
        Real & \textminus3.08 $\pm$ 0.15 & \textminus3.05 $\pm$ 0.12 & \textminus3.34 $\pm$ 0.18 & \textminus4.00 $\pm$ 0.16 & \textminus5.00 $\pm$ 0.14 & \textminus3.80 $\pm$ 0.10 \\
        BERG & \textminus3.42 $\pm$ 0.13 & \textminus3.34 $\pm$ 0.14 & \textminus3.63 $\pm$ 0.20 & \textminus4.34 $\pm$ 0.20 & \textminus5.39 $\pm$ 0.13 & \textminus4.11 $\pm$ 0.12 \\
        BERG+$\mathcal{N}$ & \textbf{\textminus3.14} $\pm$ 0.13 & \textbf{\textminus3.10} $\pm$ 0.10 & \textminus3.30 $\pm$ 0.18 & \textbf{\textminus3.97} $\pm$ 0.14 & \textbf{\textminus4.89} $\pm$ 0.11 & \textbf{\textminus3.81} $\pm$ 0.08 \\
        C2B & \textminus3.59 $\pm$ 0.15 & \textminus3.48 $\pm$ 0.20 & \textminus3.80 $\pm$ 0.21 & \textminus4.57 $\pm$ 0.27 & \textminus5.45 $\pm$ 0.06 & \textminus4.27 $\pm$ 0.15 \\
        C2B+$\mathcal{N}$ & \textminus3.21 $\pm$ 0.14 & \textminus3.17 $\pm$ 0.11 & \textbf{\textminus3.36} $\pm$ 0.17 & \textminus4.06 $\pm$ 0.15 & \textminus4.87 $\pm$ 0.08 & \textminus3.89 $\pm$ 0.09 \\
        JET & \textminus2.92 $\pm$ 0.21 & \textminus2.77 $\pm$ 0.11 & \textminus2.78 $\pm$ 0.24 & \textminus3.60 $\pm$ 0.19 & \textminus4.60 $\pm$ 0.12 & \textminus3.45 $\pm$ 0.11 \\
        DeCaF & \textminus2.91 $\pm$ 0.15 & \textminus2.97 $\pm$ 0.09 & \textminus3.13 $\pm$ 0.19 & \textminus3.93 $\pm$ 0.12 & \textminus4.82 $\pm$ 0.14 & \textminus3.67 $\pm$ 0.09 \\
        \bottomrule
    \end{tabular*}
\end{table*}

\end{document}